\documentclass[journal]{IEEEtran}

\usepackage{amsmath,amssymb,amsfonts}
\usepackage{graphicx}
\usepackage[caption=false,font=normalsize,labelfont=sf,textfont=sf]{subfig}
\usepackage{booktabs}
\usepackage{array}
\usepackage{algorithm}
\usepackage{algorithmicx}
\usepackage{algpseudocode}
\usepackage{cite}
\usepackage{url}
\usepackage{hyperref}
\usepackage[section]{placeins}
\usepackage{caption}

\usepackage{xcolor}

\newtheorem{theorem}{Theorem}

\newenvironment{proof}{\noindent\textbf{Proof:}\enspace}{\hfill$\blacksquare$\par\vspace{6pt}}

\definecolor{myorange}{rgb}{1.0, 0.5, 0.0}

\newcommand{\eigh}{\texttt{eigh}}

\DeclareMathOperator{\Tr}{Tr}
\DeclareMathOperator{\sg}{sg}

\makeatletter
\newenvironment{breakablealgorithm}
  {
   \begin{center}
     \refstepcounter{algorithm}%
     \hrule height.8pt depth0pt \kern2pt%
     \renewcommand{\caption}[2][\relax]{%
       {\raggedright\textbf{\ALG@name~\thealgorithm} ##2\par}%
       \ifx\relax##1\relax %
         \addcontentsline{loa}{algorithm}{\protect\numberline{\thealgorithm}##2}%
       \else %
         \addcontentsline{loa}{algorithm}{\protect\numberline{\thealgorithm}##1}%
       \fi
       \kern2pt\hrule\kern2pt
     }%
  }{
     \kern2pt\hrule\relax%
   \end{center}
  }
\makeatother

\begin{document}

\title{Quantum-Inspired Contrastive Mixture-of-Experts for Continuous Control}

\author{Xinghao Niu%
\thanks{Xinghao Niu is from the Department of economic informatics, Faculty of Economics, Lomonosov Moscow State University. This work is supported by the China Scholarship Council (grant no. 202308090103). Xinghao Niu has been a recipient of the CSC Scholarship since 2023.}%
}

\maketitle

\begin{abstract}
Mixture-of-Experts (MoE) architectures have been empirically demonstrated to be an effective paradigm for scaling up deep neural network parameters in LLMs. But these gating mechanisms frequently suffer from expert collapse, redundant representations for continuous control tasks under non-stationary environments. Drawing inspiration from quantum mechanics, this work proposes the quantum-inspired Contrastive Mixture-of-Experts (CMoE) with a novel spectral routing mechanism driven by the eigenvalues of a learnable gating density matrix. Experts of CMoE are partitioned into positive and negative functional components. To regulate expert training and guarantee computation stability, a three-component learning objective is further proposed: (i) a common task-specific prediction loss, (ii) constraint enforcing orthogonality between positive and negative experts, and (iii) a novel contrastive spectral entropy derived from von Neumann entropy and quantum relative entropy. CMoE is further empirically evaluated by integrating it into the Soft Actor-Critic (SAC) algorithm to replace policy and value networks on challenging continuous control benchmarks of Gymnasium MuJoCo. Extensive experimental evaluations demonstrate that CMoE achieves stable parameter scaling and significantly enhance performance robustness in the presence of environment non-stationarity.
\end{abstract}


\section{Introduction}
\label{section_Introduction}

\IEEEPARstart{D}{eep} reinforcement learning (RL) has been applied to decision-making domains across games~\cite{ref73}, robotics~\cite{ref72}, and autonomous driving~\cite{ref74}. 

But applying standard dense networks to complex continuous control still faces two primary challenges. Firstly, sample efficiency remains a severe bottleneck: mastering complex, multi-contact locomotion requires expensive sample complexity, which is usually based on millions of environment interactions, and naive dense networks fail to accelerate learning. Furthermore, improved sample efficiency can't be achieved simply by increasing parameters as increasing the parameter count of a model often hurts its final performance ~\cite{ref40}. Secondly, while general Natural Language Processing (NLP) methods rely on stationary, curated datasets, continuous control often involves non-stationary environments, which impose more challenges to sample efficiency~\cite{ref49}.

Mixture-of-Experts (MoE) architectures are proposed to merge multiple dense networks via a gating mechanism. Motivated by MoE scaling in large language models, recent deep RL methods start adopting MoE. By routing inputs to specialized experts, MoE allows RL agents to adapt to environmental changes, improving overall return in non-stationary environments~\cite{ref27,ref49}.

\subsection{Related Works}

\subsubsection{Foundations of MoE and Advances in LLMs}

MoE was firstly introduced by Jacobs et al.~\cite{ref2} and a framework of generalized linear models was later proposed by Jordan and Jacobs~\cite{ref3}. Most modern MoE layers use a routing mechanism with Softmax and Top-$K$ operator to activate only the $K$ highest-scoring experts per input~\cite{ref4,ref5,ref6, ref8}. Alternatives to standard linear-softmax routing include cosine-similarity routers~\cite{ref12,ref13,ref14}, exponential-family gating~\cite{ref15}, and Soft MoE~\cite{ref16}, which are proposed to prevent representation collapse and stabilize optimization.

To avoid expert collapse under sparse routing, training is proposed to incorporate load-balancing losses in some works~\cite{ref4}.

Recent progress in MoE has been driven primarily by Large Language Models (LLMs). A series of works, like GShard~\cite{ref10}, Switch Transformer~\cite{ref4}, GLaM~\cite{ref9},  and DeepSpeed-MoE~\cite{ref19} provide empirical evidences on that replacing dense Feed-Forward Network (FFN) layers with sparse MoE layers enables training at larger parameter scale. Models including Mixtral 8x7B~\cite{ref11}, OpenMoE~\cite{ref58}, Qwen3~\cite{ref51}, Skywork-MoE~\cite{ref52}, LLaMA-MoE~\cite{ref55,ref56,ref57}, Yuan 2.0-M32~\cite{ref62} and hybrid Transformer-Mamba models such as Jamba~\cite{ref59,ref60}, further confirmed efficiency of sparse routing for scaling up parameters by certain software engineering improvements. 

Works focusing on specific engineering issues include following. ST-MoE~\cite{ref54} focuses on solving training instabilities and uncertain quality during fine-tuning.
The DeepSeek family DeepSeekMoE~\cite{ref63} and DeepSeek-V3~\cite{ref20}) focuses on software engineering issues, for example, improving memory efficiency. Thus, these works additionally provide more evidences for efficiency of MoE.

\subsubsection{MoE variants for Continuous Control and Locomotion}
Continuous control and locomotion often involve highly nonlinear, non-stationary dynamics, in sharp contrast to language modelling, which deals with well-structured corpora. MoE architectures address this challenge by decomposing the global control policy into specialized experts. MoE for continuous control and locomotion is an active research direction. However, nonlinear, non-stationary dynamics usually impose severe limitations to MoE architectures.

Doya et al.~\cite{ref49} proposed Multiple Model-based Reinforcement Learning (MMRL) for non-stationary control tasks. The method mainly uses softmax function of the prediction errors to weight outputs of multiple modules and to gate the learning of the prediction models and the reinforcement learning controllers.

Extending this formulation, Samejima et al.~\cite{ref31} proposed a modular reinforcement learning method that achieves optimal composite value function and policy while preserving independent module learning. A new "modular reward" is introduced to combine the environmental reward with an imaginary reward, which is based on temporal differences of gating signal. Under derived condition, modular reward ensures correct global value function estimation.

Van Seijen et al.~\cite{ref32} similarly used multiple specialist experts to partition overall state space into different regions, and Takahashi et al.~\cite{ref41,ref42,ref43} applied idea of MoE to robot control in multi-agent environments.

There are series of works showing that MoE-based policy-gradient and actor-critic methods improve sample efficiency and terrain adaptation in high-dimensional bipedal, quadrupedal, and humanoid locomotion. Peng et al.~\cite{ref33} proposed Mixture of Actor-Critic Experts (MACE) for terrain-adaptive locomotion. This work shows the empirical evidence demonstrating that MoE architecture can effectively improve sample efficiency and behavioral specialization in continuous locomotion. 

Rather than selecting a single expert per step, Peng et al.~\cite{ref35} introduced Multiplicative Compositional Policies (MCP). MCP essentially employs a Product of Experts (PoE) formulation ~\cite{ref34} for composing multiple expert action distributions simultaneously to accelerate skill transfer.

Standard on-policy and off-policy algorithms such as Proximal Policy Optimization (PPO)~\cite{ref75} and Soft Actor-Critic (SAC)~\cite{ref66} use single Gaussian policies. Ren et al.~\cite{ref25} proposed Probabilistic Mixture-of-Experts (PMOE) to explore Gaussian mixture policies for capturing multimodal behaviors, but such models often fail to consistently outperform well-tuned single Gaussian policies. 

There are also efforts for developing transparent MoE policies: Akrour et al.~\cite{ref36} proposed mixture of interpretable
experts. The routing mechanism activates specialized action primitives according to their distance to designated prototypical states, which are selected from trajectory data. And Vincze et al.~\cite{ref39} proposed SMOSE based on top-1 Mixture-of-Experts architecture. However, empirical results from authors show that SAC outperforms SMOSE for most Mujoco tasks.

\subsubsection{MoE variants in other DRL domains} 

Recent studies also examine how MoE architectures improve sample efficiency and withstand non-stationarity when scaling deep reinforcement learning networks up across other DRL domains~\cite{ref1}. 

Obando-Ceron et al.~\cite{ref40} showed that incorporating Mixture-of-Expert, especially Soft MoE~\cite{ref16}, into value-based networks for Atari games can substantially improve performance across a variety of training regimes and model sizes. Thus author suggests that Mixture-of-Expert is the direction for scaling deep reinforcement learning networks.

Consistent findings are further provided by Willi et al.~\cite{ref27}. This work analyzed MoE networks under amplified non-stationarity, and provides additional evidence of the effectiveness of MoEs on strengthening DRL agents.

In visual continuous control, Huang et al.~\cite{ref28} proposed MENTOR combining an MoE backbone with task-oriented perturbations to improve sample efficiency during robotic skill acquisition. 

For quadrupedal reinforcement learning, Song et al.~\cite{ref38} developed GERM, an transformer-based MoE that achieves good performance with the limited computational cost. 

Related ensemble methods include model ensembles~\cite{ref79}, ensemble of several independent actor and critic networks (hits computational and performance ceiling quickly)~\cite{ref80}. These ensemble methods are not MoE architectures and computational cost scales up significantly as ensembles activate and train all models or networks without conditional routing. So these methods can only show limited improved performance and can't offer significant parameter scaling benefits. 

\subsubsection{Multi-Task RL, Skill Discovery, and Movement Primitives}
Multi-Task Reinforcement Learning is based on the assumption that learning from different tasks is
helpful for generalizing the knowledge from separate tasks. Thus this can result in a more effective feature extraction as compared to learning a single task, and performance benefits can be ensured by reinforcement learning~\cite{ref67,ref68,ref69,ref70,ref71}. 

In multi-task and transfer RL, Tommasino et al.~\cite{ref50} proposed Transfer Expert RL (TERL).The actor and the critic components of TERL are based on MoE that selects experts specializing in
learning the policies or value functions of different tasks.

Gimelfarb et al.~\cite{ref26} introduced a Bayesian mixture-of-experts formulations for contextual transfer by identifying localized dynamics. However, their empirical validation is predominantly confined to low-dimensional benchmarks with discrete actions.

To prevent identical representations from being learned , Hendawy et al.~\cite{ref22} introduced Mixture of Orthogonal Experts (MOORE), applying Gram-Schmidt orthogonalization so experts learn mutually orthogonal features.

Sodhani et al.~\cite{ref24} proposed CARE, which uses a transformer-based neural network that turns text instructions into semantic vectors to compute attention weights over a Mixture of Experts and use combined representation as input into vanilla SAC. 

Cheng et al.~\cite{ref23} proposed an attention-based MoE to learn a compositional policy for each task. The expert networks specialize in subspaces of multi-task representation space.

MoE models have also been applied to motion primitives and curriculum skill acquisition. Celik et al.~\cite{ref78} proposed Diverse Skill Learning (Di-SkilL1) by using Mixture of Experts, where each expert formalizes a skill as a contextual motion primitive. Di-SkilL optimizes each expert and its context distribution to a maximum entropy objective that incentivizes learning diverse skills in similar contexts. 

In imitation learning and human-robot interaction, mixtures of motor primitives (only similar with MoE) have been used to generalize striking motions in robot table tennis~\cite{ref44},
avoid mode collapse with mixture density networks ~\cite{ref46}, imitate human behavior
in case of versatile demonstrations~\cite{ref47}, learn human–robot interactions from demonstrations (MoveInt)~\cite{ref48}, and estimating multiple constraints corresponding to different types of experts~\cite{ref29}.

\subsection{Motivation and Proposed Framework}

So far, no MoE variant is able to deliver the scaling benefits observed in large language models to continuous control tasks, especially complicated ones. Non-stationary dynamics are the primary cause of performance degradation in continuous control. 

In this paper, it's assumed that MoE is an essetial formulation through which deep learning can be further bridged with quantum mechanics. The equation of primary interest to the author is the time-independent Schr\"{o}dinger equation, $\hat{H}|\psi_n\rangle = E_n|\psi_n\rangle$, where the Hamiltonian admits the spectral decomposition $\hat{H} = \sum_{n} E_n |\psi_n\rangle\langle\psi_n|$. Hamiltonian's spectral decomposition appears essential but generally speaking, we can't expect that a neural network formulated purely from products of orthogonal vectors can learn meaningful representations. Motivated by this restriction, the author aims to modify the Hamiltonian's spectral decomposition into a novel learnable MoE architecture. 

This work introduces a novel quantum-inspired Contrastive Mixture-of-Experts (CMoE) formulation as a general purpose deep neural network. CMoE employs a spectral routing mechanism that computes eigenvalues of a gating density matrix. Within this framework, experts are partitioned into positive and negative groups. To train the model, this work introduces a composite objective consisting of three components. First component minimizes the error between aggregated output of CMoE and the ground truth target. Second component enforces orthogonality between negative experts and positive experts. Third component introduces a novel contrastive spectral entropy, which is a derivation from quantum relative entropy and von Neumann entropy. To assess its effectiveness for scaling up parameters, CMoE is integrated into Soft-Actor-Critic (SAC), replacing policy and value network across challenging Gymnasium MuJoCo continuous control benchmarks. The experiment results confirm that CMoE effectively scales network parameters up while significantly improving learning performance and stability for most complicated Gymnasium MuJoCo benchmarks in the presence of environment's non-stationarity.

\subsection{Contributions and Paper Organization}
The primary contributions of this work include the following:
\begin{itemize}
    \item This paper proposes the Quantum-Inspired Contrastive Mixture-of-Experts (CMoE) as a general purpose deep neural network, introducing a spectral routing mechanism. Thus, this work establishes connection between deep learning and quantum mechanics under general MoE framework.
    \item This work establishes a three-component learning objective that integrates task-specific prediction loss, a orthogonality constraint between positive and negative experts, and a contrastive spectral entropy loss derived from quantum relative entropy and von Neumann entropy to prevent expert collapse and ensure stability of computation.
    \item This study empirically validates the scalability and robustness of the CMoE architecture by integrating it into Soft Actor-Critic (SAC) across challenging Gymnasium MuJoCo benchmarks, confirming that it mitigates performance degradation caused by environment non-stationarity when scaling up parameters.
\end{itemize}

The remainder of this work is organized into the following sections: 
Section~\ref{section_Proposed Methodology} introduces the proposed CMoE architecture, three-component learning objective and training loop algorithm as a deep neural network.
Section~\ref{section_Experiment} details the algorithm of integrating CMoE with SAC, experimental evaluations and comparative analyses on Gymnasium MuJoCo continuous control benchmarks.
Section~\ref{section_Conclusion} summarizes the findings and concludes the paper.

\section{Proposed Methodology}
\label{section_Proposed Methodology}

\subsection{Foundations}
Spectral routing mechanism is fully proposed in this section. Here M positive FNN experts are defined as
$X_k^{+} = \mathrm{FNN}_k^{+}(H_{in}), k \in \{1,...,M\}$ and N negative FNN experts are defined as $X_j^{-} = \mathrm{FNN}_j^{-}(H_{in}),  j \in \{1,...,N\}$, with $H_{in}$ denoted as input for neural network.

Learnable gating base matrix as a square matrix is defined as  $A \in \mathbb{R}^{(M+N) \times (M+N)}$, which can be pre-initialized.

 Gating density matrix is then calculated based on gating base matrix as:
\begin{equation}
\label{eq:rho_gate}
\rho_{\mathrm{gate}} = \frac{A A^{\mathrm{T}}}{\Tr(A A^{\mathrm{T}})}
\end{equation}

Spectral routing weights are eigenvalues of gating density matrix:
\begin{equation}
w = \text{Eigenvalues}(\rho_{gate})
\end{equation}

Because calculated eigenvalues are automatically sorted as $w_1 \leq \cdots \leq w_{M}$, then first M eigenvalues are assigned to positive experts and are denoted as:
\begin{equation}
w^{+} = w[:M]
\end{equation}

And next N eigenvalues are assigned to negative experts:
\begin{equation}
w^{-} = w[M:]
\end{equation}

The aggregate outputs of positive experts and negative experts are then: 
\begin{equation}
X_{pos} = \sum_{k=1}^{M} w_k^{+} X_k^{+}
\end{equation}

\begin{equation}
X_{neg} = \sum_{j=1}^{N} w_j^{-} X_j^{-}
\end{equation}

Final output of quantum-inspired CMoE is then: 
\begin{equation}
Y_{pred} = X_{pos} - X_{neg}
\end{equation}

To obtain components of proposed loss function, two learnable matrices, namely $W_{pos}$ and $W_{neg}$ are used to project $X_{pos}$ and $X_{neg}$ to square matrices $M^{+}$ and $M^{-}$ firstly:
\begin{equation}
M^{+} = X_{pos} \cdot W_{pos}
\end{equation}

\begin{equation}
M^{-} = X_{neg} \cdot W_{neg}
\end{equation}

Then two density matrices are calculated as:
\begin{equation}
\rho^{+} = \dfrac{M^{+} \cdot (M^{+})^{T}}
{\Tr\left(M^{+} \cdot (M^{+})^{T}\right)}
\end{equation}

\begin{equation}
\rho^{-} = \dfrac{M^{-} \cdot (M^{-})^{T}}
{\Tr\left(M^{-} \cdot (M^{-})^{T}\right)}
\end{equation}

 Eigenvalues and eigenvectors are extracted via spectral decomposition, which is denoted as \eigh$(\rho)$ in Algorithm~\ref{alg:cmoe}. \\
\begin{equation}
\rho^{+} = V \Lambda_{+} V^{T}
\end{equation}
\begin{equation}
\rho^{-} = W \Lambda_{-} W^{T}.
\end{equation}
Negative experts' eigenvalues (it's termed as negative eigenvalues for short in following sections) are indexed as $\lambda^{-} = (\lambda_1^{-}, \dots, \lambda_d^{-})$ in ascending order ($0 < \lambda_1^{-} \le \dots \le \lambda_d^{-}$) and positive experts' eigenvalues (it's termed as positive eigenvalues for short in following sections) are indexed as $\lambda^{+} = (\lambda_1^{+}, \dots, \lambda_d^{+})$ into descending order ($\lambda_1^{+} \ge \dots \ge \lambda_d^{+} > 0$).

\subsection{Loss function}
 Specialized loss function for quantum-inspired CMoE is proposed as followings:
 \begin{equation}
L_{Total} \leftarrow L_{basic} + L_{ortho} + L_{ent}
\end{equation}
which must contain at least following three fundamental components. Then it's minimum configuration for loss function of quantum-inspired CMoE.

First component is general output loss $L_{basic}$, 
and it's a very common configuration in deep learning for minimizing distance between the  aggregated output of quantum-inspired CMoE and the
ground truth target $Y$. Loss can be, for example, MSE:
\begin{equation}
L_{basic} = \mathrm{Loss}(Y_{pred}, Y)
\end{equation}

A orthogonality constraint $L_{ortho}$ is proposed to enforce negative experts to be orthogonal to the positive experts:
\begin{equation}
L_{ortho} = \Tr(\rho^{+} \cdot \rho^{-})
\end{equation}

A novel contrastive spectral entropy $L_{ent}$ is proposed as:
\begin{equation}
L_{ent} = \sum\limits_{i=1}^{d} \lambda_i^{-} \log(\lambda_i^{-}\cdot\sg(\lambda_i^{+}))
\end{equation}

where $\sg(\cdot)$ denotes Stop-Gradient operator.

The loss function component of contrastive spectral entropy is derived from Quantum Relative Entropy and Von Neumann Entropy. Following theorems prove: firstly, how this entropy-derived loss forces negative experts to fill the gaps that are left by positive experts. Secondly, how numerical stability is guaranteed during training to avoid crashing.

Recall Von Neumann entropy of a density matrix $\rho$ is defined as
\begin{equation}
\label{eq:von_neumann}
S(\rho) = -\Tr(\rho \log \rho).
\end{equation}
 Recall that because of eigendecomposition $\rho = \sum_{i=1}^H \lambda_i |v_i\rangle\langle v_i|$ ( $\lambda_i \ge 0$ and $\sum_i \lambda_i = 1$ ), the operator trace in \eqref{eq:von_neumann} is  equal to the Shannon entropy of eigenvalues:
\begin{equation}
\label{eq:spectral_entropy}
S(\rho) = -\sum_{i=1}^H \lambda_i \log \lambda_i.
\end{equation}

\begin{theorem}[Spectral Inversion]
\label{thm:spectral_inversion}
Let the quantum relative entropy of $\hat{\rho}$ and $\hat{\sigma}$ be $S(\hat{\rho} \,\|\, \hat{\sigma}) = \Tr(\hat{\rho} \log \hat{\rho}) - \Tr(\hat{\rho} \log \hat{\sigma})$. With positive eigenvalues $\lambda_1^{+} \ge \dots \ge \lambda_d^{+} > 0$ fixed under Stop-Gradient operator $\sg(\cdot)$, a density operator with negative eigenvalues $\hat{\rho}^{-} = \sum_{i=1}^d \lambda_i^{-} |i\rangle\langle i|$ and a density operator with inverted positive eigenvalues $\tilde{\rho}^{+} = \sum_{i=1}^d \tilde{\lambda}_i^{+} |i\rangle\langle i|$, are defined based on a shared canonical basis $\{|i\rangle\}_{i=1}^d$  where
\begin{equation}
\tilde{\lambda}_i^{+} = \frac{1 / \sg(\lambda_i^{+})}{Z}, \qquad Z = \sum_{j=1}^d \frac{1}{\sg(\lambda_j^{+})}.
\end{equation}
$L_{\mathrm{ent}}$ can be proved to be different from $S(\hat{\rho}^{-} \,\|\, \tilde{\rho}^{+})$ only by a constant: $S(\hat{\rho}^{-} \,\|\, \tilde{\rho}^{+}) = L_{\mathrm{ent}} + \log Z$. Over the ordered simplex $\Delta_{\uparrow}^{d-1} = \{\lambda^{-} \in \mathbb{R}^d : 0 \le \lambda_1^{-} \le \dots \le \lambda_d^{-},\, \sum_{i=1}^d \lambda_i^{-} = 1\}$, the unique optimal negative eigenvalue $\lambda^{-*}$ minimizing $L_{\mathrm{ent}}$ is inversely proportional to the positive eigenvalue $\lambda^{+}$:
\begin{equation}
\lambda_i^{-*} = \frac{\frac{1}{\lambda_i^{+}}}{\sum_{j=1}^d \frac{1}{\lambda_j^{+}}}, \qquad \forall i \in \{1, \dots, d\}.
\end{equation}
\end{theorem}

\begin{proof}
 Because $\rho^{+}$ and $\rho^{-}$ are decomposed to different eigenbases (with $V \neq W$), comparisons are made based on common canonical basis $\{|i\rangle\}_{i=1}^d$. As $\lambda_i^{+} > 0$ for all $i$, we have $\tilde{\lambda}_i^{+} > 0$ and $\sum_{i=1}^d \tilde{\lambda}_i^{+} = \frac{1}{Z}\sum_{i=1}^d \frac{1}{\sg(\lambda_i^{+})} = 1$; then $\tilde{\rho}^{+}$ is a valid positive-definite density operator with unit trace.

Because $\hat{\rho}^{-}$ and $\tilde{\rho}^{+}$ are diagonal in $\{|i\rangle\}_{i=1}^d$, they commute, and their quantum relative entropy can be written as:
\begin{align}
&S(\hat{\rho}^{-} \,\|\, \tilde{\rho}^{+}) \notag\\
&= \Tr(\hat{\rho}^{-} \log \hat{\rho}^{-}) - \Tr(\hat{\rho}^{-} \log \tilde{\rho}^{+}) \\
&= \sum_{i=1}^d \lambda_i^{-} \log \lambda_i^{-} - \sum_{i=1}^d \lambda_i^{-} \log\!\left(\frac{1 / \sg(\lambda_i^{+})}{Z}\right)  \\
&= \sum_{i=1}^d \lambda_i^{-} \log \lambda_i^{-} + \sum_{i=1}^d \lambda_i^{-} \log \sg(\lambda_i^{+}) + \left(\sum_{i=1}^d \lambda_i^{-}\right) \log Z \\
&= L_{\mathrm{ent}} + \log Z,
\end{align}
where $\sum_{i=1}^d \lambda_i^{-} = 1$ (recall the convention $0 \log 0 := 0$). Since $\sg(\lambda^{+})$ treats $\lambda^{+}$ as constant in backpropagation, $\nabla_{\lambda^{-}} \log Z = 0$, so minimizing $L_{\mathrm{ent}}$ over $\lambda^{-}$ is equivalent to minimizing $S(\hat{\rho}^{-} \,\|\, \tilde{\rho}^{+})$.

The optimization problem now can be formulated by relaxing the ordering constraint and optimizing over the full simplex $\Delta^{d-1}$ :
\begin{equation}
\min_{\lambda^{-} \in \Delta^{d-1}} \sum_{i=1}^d \lambda_i^{-} \log \lambda_i^{-} + \sum_{i=1}^d \lambda_i^{-} \log \sg(\lambda_i^{+}).
\end{equation}
On the interior $\mathbb{R}_{>0}^d$, the Hessian of $L_{\mathrm{ent}}$ is $\nabla^2 L_{\mathrm{ent}}(\lambda^{-}) = \mathrm{diag}(1/\lambda_1^{-}, \dots, 1/\lambda_d^{-}) \succ 0$, so $L_{\mathrm{ent}}$ is strictly convex on $\Delta^{d-1}$. As any $\lambda_i^{-} \to 0^{+}$, $\frac{\partial L_{\mathrm{ent}}}{\partial \lambda_i^{-}} = \log \lambda_i^{-} + 1 + \log \sg(\lambda_i^{+}) \to -\infty$, which excludes any minimizer on the boundary $\lambda_i^{-} = 0$. Hence a unique global minimum exists in the strict interior $\lambda_i^{-} > 0$.

This interior minimum can be then found by the method of Lagrange multipliers. Lagrangian function with a multiplier $\mu \in \mathbb{R}$ is defined as:
\begin{align}
&\mathcal{L}(\lambda^{-}, \mu) \notag\\
&= \sum_{i=1}^d \lambda_i^{-} \log \lambda_i^{-} + \sum_{i=1}^d \lambda_i^{-} \log \sg(\lambda_i^{+}) + \mu \left( \sum_{i=1}^d \lambda_i^{-} - 1 \right).
\end{align}
Setting the partial derivative $\frac{\partial \mathcal{L}}{\partial \lambda_i^{-}}$ to zero gives:
\begin{equation}
\frac{\partial \mathcal{L}}{\partial \lambda_i^{-}} = \log \lambda_i^{-} + 1 + \log \sg(\lambda_i^{+}) + \mu = 0,
\end{equation}
which can be rewritten as:
\begin{equation}
\log\!\big(\lambda_i^{-} \cdot \sg(\lambda_i^{+})\big) = -(\mu + 1).
\end{equation}
Taking the exponential on both sides:
\begin{equation}
\lambda_i^{-} \cdot \sg(\lambda_i^{+}) = e^{-(\mu+1)} = C,
\end{equation}
where $C > 0$ is a constant. Solving for $\lambda_i^{-*}$ gives $\lambda_i^{-*} = \frac{C}{\sg(\lambda_i^{+})}$. Substituting this into $\sum_{j=1}^d \lambda_j^{-*} = 1$ finds $C$:
\begin{equation}
\sum_{j=1}^d \frac{C}{\sg(\lambda_j^{+})} = 1 \implies C = \frac{1}{\sum_{j=1}^d \frac{1}{\sg(\lambda_j^{+})}}.
\end{equation}
Substituting $C$ back and dropping $\sg(\cdot)$ into expression of $\lambda_i^{-*}$ gives:
\begin{equation}
\lambda_i^{-*} = \frac{\frac{1}{\lambda_i^{+}}}{\sum_{j=1}^d \frac{1}{\lambda_j^{+}}}.
\end{equation}
Because positive eigenvalues are ordered as $\lambda_1^{+} \ge \lambda_2^{+} \ge \dots \ge \lambda_d^{+} > 0$, their reciprocals then satisfy $\frac{1}{\lambda_1^{+}} \le \frac{1}{\lambda_2^{+}} \le \dots \le \frac{1}{\lambda_d^{+}}$, and dividing by $Z > 0$ yields $0 < \lambda_1^{-*} \le \lambda_2^{-*} \le \dots \le \lambda_d^{-*}$. Because the unique global minimizer $\lambda^{-*}$ on $\Delta^{d-1}$ already lies within the ordered subset $\Delta_{\uparrow}^{d-1} \subset \Delta^{d-1}$, it is also the unique global minimizer over $\Delta_{\uparrow}^{d-1}$.
\end{proof}

\begin{theorem}[Eigenvalue Repulsion]
\label{thm:eigenvalue_repulsion}
The $L_{\mathrm{ent}}$ guarantees distinct eigenvalues in backpropagation. If $\rho^{+}$ has strictly distinct eigenvalues ($\lambda_1^{+} > \lambda_2^{+} > \dots > \lambda_d^{+} > 0$) with minimum gap $\Delta_{\min}^{+} = \min_{k \neq m} |\lambda_k^{+} - \lambda_m^{+}| > 0$, then $\lambda^{-*}$ satisfies a guaranteed minimum separation for every pair $k \neq m$:
\begin{equation}
|\lambda_k^{-*} - \lambda_m^{-*}| \ge \frac{\lambda_d^{+} \, \Delta_{\min}^{+}}{d \, (\lambda_1^{+})^2} > 0,
\end{equation}
thereby avoiding division-by-zero in process of computing gradient because of $\lambda_k^{-*} - \lambda_m^{-*} \neq 0$.
\end{theorem}

\begin{proof}
During backpropagation through eigendecomposition ($\rho^{-} = W \Lambda_{\mathrm{-}} W^{\mathrm{T}}$), division-by-zero singularities in Jacobians, thus non-differentiability arises only when two eigenvalues of the same matrix become identical ($\lambda_k^{-} = \lambda_m^{-}$ for $k \neq m$).

Suppose $\lambda_1^{+} > \lambda_2^{+} > \dots > \lambda_d^{+} > 0$, so $\Delta_{\min}^{+} = \min_{k \neq m} |\lambda_k^{+} - \lambda_m^{+}| > 0$. By \textbf{Theorem~\ref{thm:spectral_inversion}}, $\lambda_k^{-*} = \frac{1}{Z \lambda_k^{+}}$, where $Z = \sum_{j=1}^d \frac{1}{\lambda_j^{+}}$. For any $k \neq m$, the exact spectral separation between $\lambda_k^{-*}$ and $\lambda_m^{-*}$ is:
\begin{equation}
|\lambda_k^{-*} - \lambda_m^{-*}|
= \frac{1}{Z} \left| \frac{1}{\lambda_k^{+}} - \frac{1}{\lambda_m^{+}} \right|
= \frac{|\lambda_k^{+} - \lambda_m^{+}|}{Z \, \lambda_k^{+} \lambda_m^{+}}.
\end{equation}
Since $\lambda_j^{+} \ge \lambda_d^{+} > 0$ for all $j \in \{1, \dots, d\}$, we have $Z = \sum_{j=1}^d \frac{1}{\lambda_j^{+}} \le \frac{d}{\lambda_d^{+}}$, and thus $\frac{1}{Z} \ge \frac{\lambda_d^{+}}{d}$. Moreover, since $\lambda_k^{+} \le \lambda_1^{+}$ and $\lambda_m^{+} \le \lambda_1^{+}$, we have $\lambda_k^{+} \lambda_m^{+} \le (\lambda_1^{+})^2$. Combining bounds above with $|\lambda_k^{+} - \lambda_m^{+}| \ge \Delta_{\min}^{+}$ yields:
\begin{equation}
|\lambda_k^{-*} - \lambda_m^{-*}| \ge \frac{\lambda_d^{+} \, \Delta_{\min}^{+}}{d \, (\lambda_1^{+})^2} > 0 \implies \lambda_k^{-*} - \lambda_m^{-*} \neq 0 \quad \forall k \neq m.
\end{equation}
So, distinct positive eigenvalues strictly repel the negative eigenvalues away from being identical, keeping the gradient calculation numerically stable.
\end{proof}

\subsection{Algorithm}
The complete training loop for quantum-inspired CMoE is summarized in Algorithm~\ref{alg:cmoe} with individual stages detailed.

\begin{breakablealgorithm}
\caption{Training loop for quantum-inspired CMoE as general purpose deep neural network}
\label{alg:cmoe}
\begin{algorithmic}[1]
\State \textbf{Inputs (Dataset \& Hyperparameters):}
\Statex \quad $\mathcal{D}$: Dataset with batches of
$(H_{in}, Y)$
\Statex \quad $Y$: Ground-truth target
\Statex \quad $\eta$: Learning rate for optimizer
\Statex \quad $M$: Number of positive experts
\Statex \quad $N$: Number of negative experts
\Statex \quad $M=N$
\State \textbf{Trainable parameters (Initialization):}
\Statex \quad $\theta_{FNN}^{+} = \{\theta_1^{+}, \ldots, \theta_M^{+}\}$:
Weights for the $M$ Positive FNN Experts.
\Statex \quad $\theta_{FNN}^{-} = \{\theta_1^{-}, \ldots, \theta_N^{-}\}$:
Weights for the $N$ Negative FNN Experts.
\Statex \quad $W_{pos}, W_{neg}$: Projection
matrices for mapping $X_{pos}$ and $X_{neg}$ to square matrices $M^{+}$ and $M^{-}$.
\Statex \quad $A \in \mathbb{R}^{(M+N) \times (M+N)}$: Gating base matrix.
\Statex \quad $\theta_{All} \leftarrow \{\theta_{FNN}^{+}, \theta_{FNN}^{-},
W_{pos}, W_{neg}, A\}$: All trainable parameters.
\For{epoch $= 1$ to $E$}
  \For{batch $(H_{in}, Y)$ in $\mathcal{D}$}
    \State \textbf{Step 1: FNN Forward Pass}
    \For{$k = 1$ to $M$}
      \State $X_k^{+} \leftarrow \mathrm{FNN}_k^{+}(H_{in}, \theta_k^{+})$
    \EndFor
    \For{$j = 1$ to $N$}
      \State $X_j^{-} \leftarrow \mathrm{FNN}_j^{-}(H_{in}, \theta_j^{-})$
    \EndFor
    \State \textbf{Step 2: Spectral Routing and Aggregation}
    \State $\rho_{gate} \leftarrow \dfrac{A(A)^{T}}{\Tr\left(A(A)^{T}\right)}$
    \State $w \leftarrow \text{Eigenvalues}(\rho_{gate})$
    \State $w^{+} \leftarrow w[:M]$, \quad $w^{-} \leftarrow w[M:]$
    \State $X_{pos} \leftarrow \sum\limits_{k=1}^{M} w_k^{+} X_k^{+}$
    \State $X_{neg} \leftarrow \sum\limits_{j=1}^{N} w_j^{-} X_j^{-}$
    \State $Y_{pred} \leftarrow X_{pos} - X_{neg}$
      \Comment{Output of CMoE}
    \State \textbf{Step 3: Post-Aggregation Projection}
    \State $\rho^{+} \leftarrow
      \text{ToDensityMatrix}(X_{pos}, W_{pos})$
    \State $\rho^{-} \leftarrow
      \text{ToDensityMatrix}(X_{neg}, W_{neg})$
    \State \textbf{Step 4: Spectral Decomposition}
    \State $V, \Lambda_{+} \leftarrow \eigh(\rho^{+})$
      \Comment{Extract Positive Eigenvalues $\lambda^{+}$}
    \State $W, \Lambda_{-} \leftarrow \eigh(\rho^{-})$
      \Comment{Extract Negative Eigenvalues $\lambda^{-}$}
    \State \textbf{Step 5: Loss Computation} 
    \Statex \quad (note: \texttt{StopGrad()} = \texttt{detach()})
    \State $L_{basic} \leftarrow \mathrm{Loss}(Y_{pred}, Y)$
    \State $L_{ortho} \leftarrow
      \Tr\big(\text{StopGrad}(\rho^{+}) \cdot \rho^{-}\big)$
    \State $L_{ent} \leftarrow
      \sum\limits_{i=1}^{d}\lambda_i^{-}\,
      \log(\lambda_i^{-}\cdot\text{StopGrad}(\lambda_i^{+}))$
    \State $L_{Total} \leftarrow L_{basic} + L_{ortho} + L_{ent}$
    \State \textbf{Step 6: Backpropagation \& Parameter Optimization}
    \State Compute Gradients:
      $\nabla_{\theta} L_{\text{Total}} \leftarrow
      \dfrac{\partial L_{\text{Total}}}{\partial \theta_{\mathrm{All}}}$
    \State Update Parameters:
      $\Theta_{\mathrm{All}} \leftarrow
      \text{OptimizerStep}(\Theta_{\mathrm{All}},
      \nabla_{\theta} L_{\text{Total}}, \eta)$
  \EndFor
\EndFor
\State \textbf{return} $\theta_{\mathrm{All}}^{*}$
\end{algorithmic}
\end{breakablealgorithm}


\vspace{6pt}
\noindent\rule{\columnwidth}{0.8pt}\vspace{0.5pt}
\noindent\textbf{Function} ToDensityMatrix$(X, W)$ \par\vspace{0.1pt}
\noindent\rule{\columnwidth}{0.4pt}

\begin{algorithmic}[1]
\State $M \leftarrow X \cdot W$
\State $K \leftarrow M \cdot M^{T}$
  \Comment{Ensure Positive Semi-Definite}
\State $\tau \leftarrow \Tr(K)$
\State \textbf{return} $K / (\tau + \epsilon)$
\end{algorithmic}

\vspace{-4pt}\noindent\rule{\columnwidth}{0.8pt}
\vspace{6pt}


\FloatBarrier

\section{Experiment}
\label{section_Experiment}

\subsection{Methodology}
Experiments are aimed to explore the effectiveness of quantum-inspired CMoE on improving the sample efficiency and stability of deep reinforcement learning algorithm for challenging continuous control tasks when scaling up parameters of neural networks.  

As quantum-inspired CMoE is a general purpose deep neural network, it's integrated into SAC algorithm (learned temperature) by replacing its MLPs fully, which are designed purposely for maintaining training stability under the non-stationary physical simulation data. For CMoESAC see Algorithm ~\ref{alg:cmoe_sac_short} (modified based on ~\cite{ref66}).

CMoESAC is then compared to prior techniques on challenging continuous control tasks from Gymnasium MuJoCo. Version 4 environments (Walker2D-v4, HalfCheetah-v4, Ant-v4, HumanoidStandup-v4, Humanoid-v4) are employed to avoid known artifacts that have arisen from version 2 environments.  
  
The CMoESAC is evaluated against several DRL and mixture-of-experts baselines for continuous-control. For DRL baselines—specifically DDPG, PPO, TD3, and SAC (with learned temperature) — the official implementations from CleanRL ~\cite{ref81} are adopted. Additionally, comparisons involve two MoE variants: MoESAC, constructed by replacing the policy and value MLPs in CleanRL’s SAC with classical softmax-gated Mixture of Experts, and PMoESAC, evaluated directly based on the authors' original implementation ~\cite{ref25}.\footnote{\url{https://github.com/quantumiracle/Popular-RL-Algorithms/blob/master/pmoe_sac.py}}

Computation is conducted on AutoDL platform using NVIDIA GeForce RTX 5090 GPUs. For all compared methods, experiments are conducted across five random seeds. Solid line represents mean of episodic return and shaded area indicates standard deviation over the five trials.

\setcounter{algorithm}{1}
\begin{breakablealgorithm}
\caption{CMoESAC}
\label{alg:cmoe_sac_short}
\begin{algorithmic}[1]
\Require replay buffer $\mathcal{D} \leftarrow \emptyset$; 
\Statex \quad learning rates $\lambda_Q, \lambda_\pi, \lambda_\alpha$; 
\Statex \quad target weights $\bar{\theta}_i \leftarrow \theta_i$; 
\Statex \quad target entropy $\bar{\mathcal{H}}$;
\Statex \quad $c$ = 0.05 ; 
\Statex \quad $M$ number of positive experts; 
\Statex \quad $N$ number of negative experts ; 
\Statex \quad $M = N$
\For{each iteration}
    \State Sample $a_t \sim \pi_\phi^{\text{CMoE}}(\cdot|s_t)$, store $(s_t, a_t, r_t, s_{t+1}) \to \mathcal{D}$
    
    \For{each gradient step}
        \State Sample batch $\mathcal{B} \sim \mathcal{D}$
        \State Sample next action $a' \sim \pi_\phi^{\text{CMoE}}(\cdot|s')$
        \State $y \leftarrow r + \gamma \left( \min_{j=1,2} Q_{\bar{\theta}_j}^{\text{CMoE}}(s', a') - \alpha \log \pi_\phi^{\text{CMoE}}(a' | s') \right)$
        
        \State \textbf{Update CMoE Critics} $\theta_i$ for $i \in \{1, 2\}$:
        \State Forward pass for critic networks:
        \State $[Q_{\theta_i}^{\text{CMoE}}(s, a), X_{\text{pos}}^{Q_i}, X_{\text{neg}}^{Q_i}, W_{\text{pos}}^{Q_i}, W_{\text{neg}}^{Q_i}] \leftarrow \text{Critic}_i(s, a)$
        \State Compute $L_{ortho}$ and $L_{ent}$ :
        \State $\mathcal{R}_{\text{loss}}^{Q_i} \leftarrow \text{LossComponents}(X_{\text{pos}}^{Q_i}, X_{\text{neg}}^{Q_i}, W_{\text{pos}}^{Q_i}, W_{\text{neg}}^{Q_i}) \quad \text{for } i \in \{1, 2\}$
        \State Joint Critic Loss:
        \State $\mathcal{L}_Q(\theta_1, \theta_2) \leftarrow \sum_{i=1}^2 \left[ \text{MSE}\big(Q_{\theta_i}^{\text{CMoE}}(s, a), y\big) + c \mathcal{R}_{\text{loss}}^{Q_i} \right]$
        \State Update Critics Parameters: $\theta_{1,2} \leftarrow \theta_{1,2} - \lambda_Q \big(\nabla_{\theta_{1,2}} \mathcal{L}_Q(\theta_1, \theta_2))$
        
        \State \textbf{Update CMoE Actor} $\phi$ ($\tilde{a} \sim \pi_\phi^{\text{CMoE}}(\cdot|s)$):
        
       \State $[\tilde{a}, \log \pi_\phi^{\text{CMoE}}(\tilde{a}|s), X_{\text{pos}}^\pi, X_{\text{neg}}^\pi, W_{\text{pos}}^\pi, W_{\text{neg}}^\pi] \leftarrow \text{Actor}(s)$
        \State $\mathcal{R}_{\text{loss}}^\pi \leftarrow \text{LossComponents}(X_{\text{pos}}^\pi, X_{\text{neg}}^\pi, W_{\text{pos}}^\pi, W_{\text{neg}}^\pi)$
        \State $\mathcal{L}_\pi(\phi) \leftarrow \mathbb{E}\left[ \alpha \log \pi_\phi^{\text{CMoE}}(\tilde{a}|s) - \min_{j \in \{1,2\}} Q_{\theta_j}^{\text{CMoE}}(s, \tilde{a}) \right] + c \mathcal{R}_{\text{loss}}^\pi$
        \State Update Actor: $\phi \leftarrow \phi - \lambda_\pi \,\nabla_\phi \mathcal{L}_\pi(\phi)$
            
        \State \textbf{Update Temperature \& Target Critics}:
        \State $\alpha \leftarrow \alpha - \lambda_\alpha \nabla_\alpha \mathbb{E}\left[ -\alpha \log \pi_\phi^{\text{CMoE}}(\tilde{a}|s) - \alpha \bar{\mathcal{H}} \right]$
        \State $\bar{\theta}_i \leftarrow \tau \theta_i + (1 - \tau)\bar{\theta}_i \quad \text{for } i \in \{1, 2\}$
    \EndFor
\EndFor
\State \textbf{Output}: $\theta_{1}$, $\theta_{2}$, $\phi$
\end{algorithmic}
\end{breakablealgorithm}

\raggedbottom
\subsection{Experiment results}
\begin{figure}[H]
  \centering
  \subfloat[]{\includegraphics[width=0.32\columnwidth]{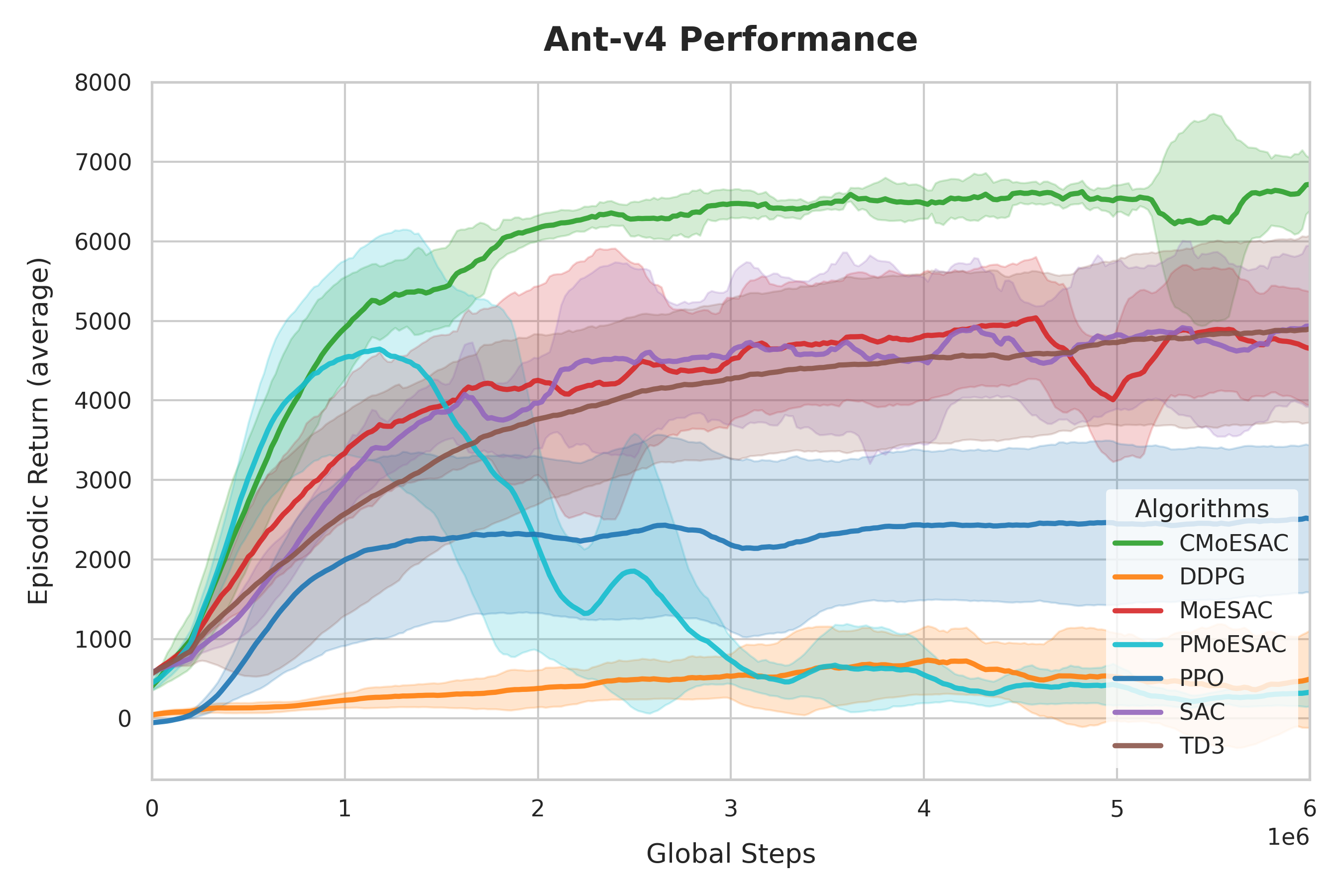}}\hfill
  \subfloat[]{\includegraphics[width=0.32\columnwidth]{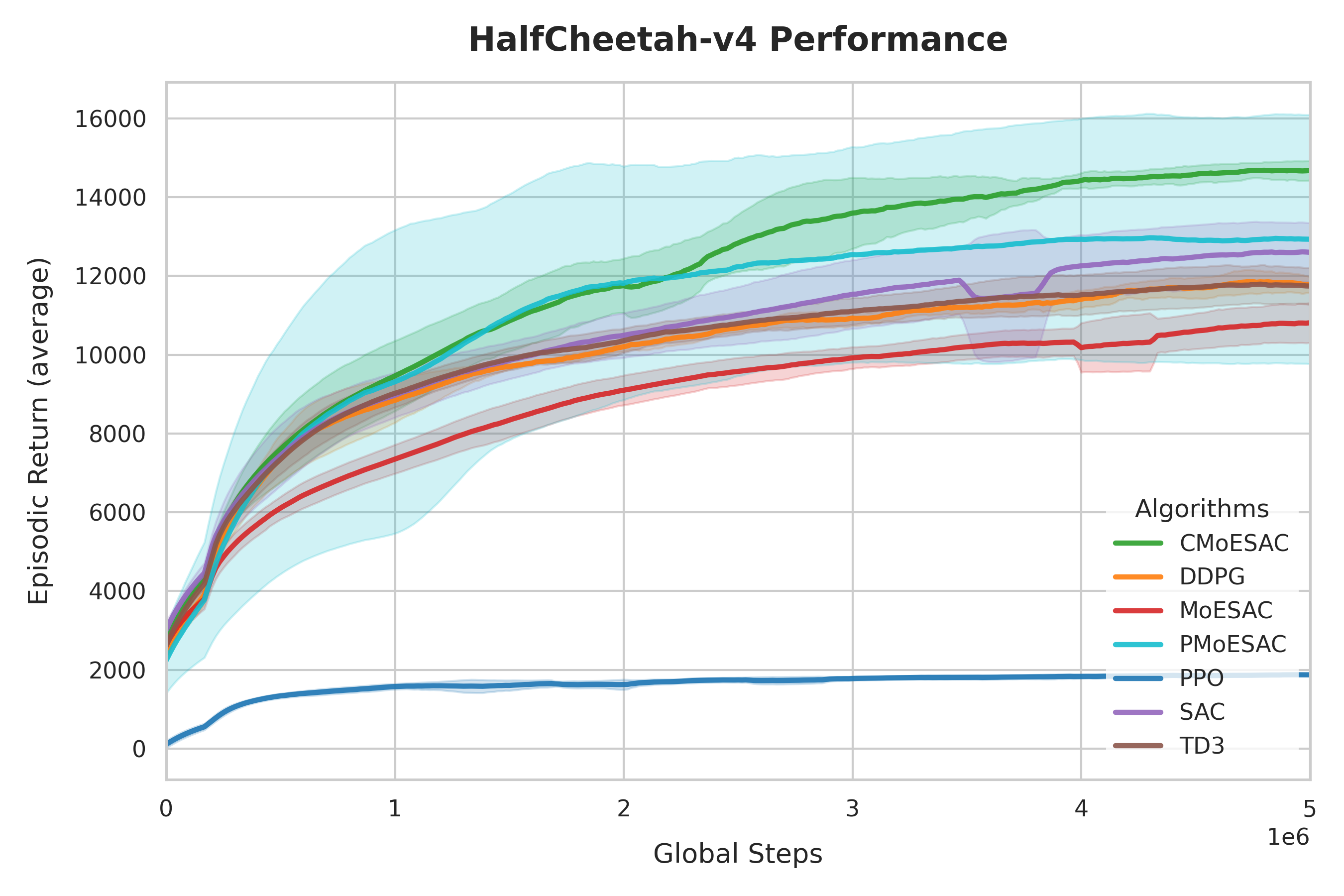}}\hfill
  \subfloat[]{\includegraphics[width=0.32\columnwidth]{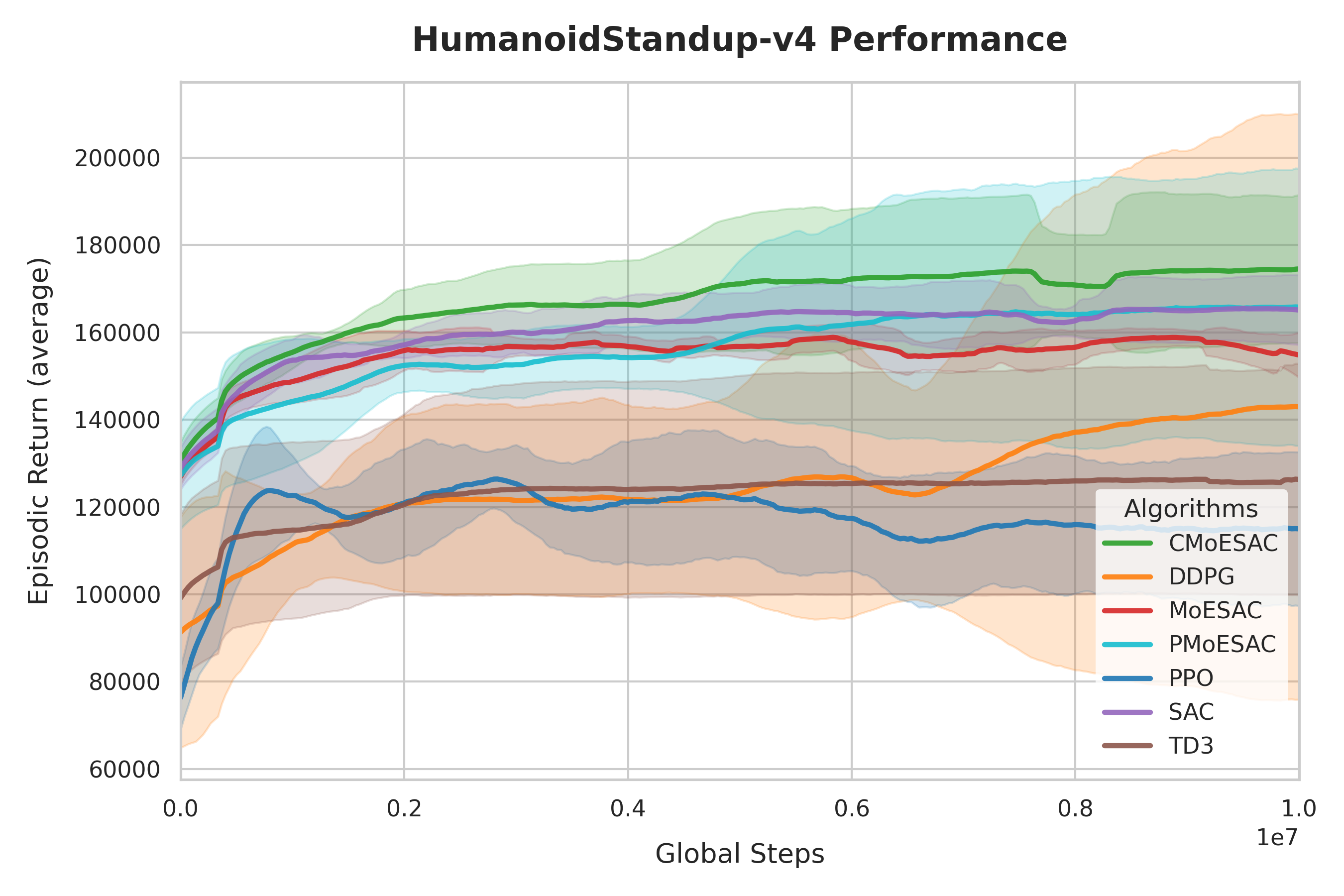}}\
  \vspace{0.3em} 
  \subfloat[]{\includegraphics[width=0.32\columnwidth]{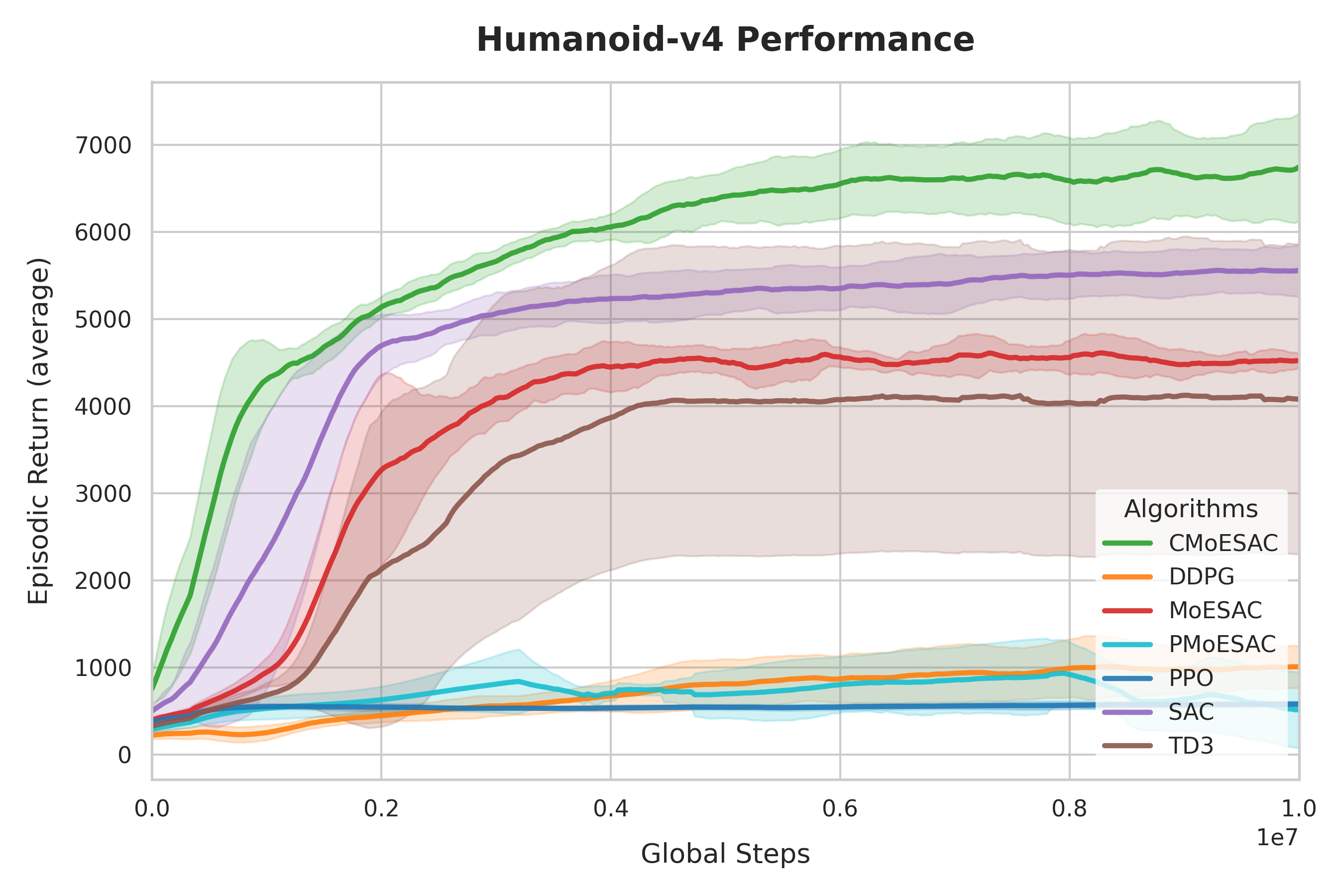}}\
  \subfloat[]{\includegraphics[width=0.32\columnwidth]{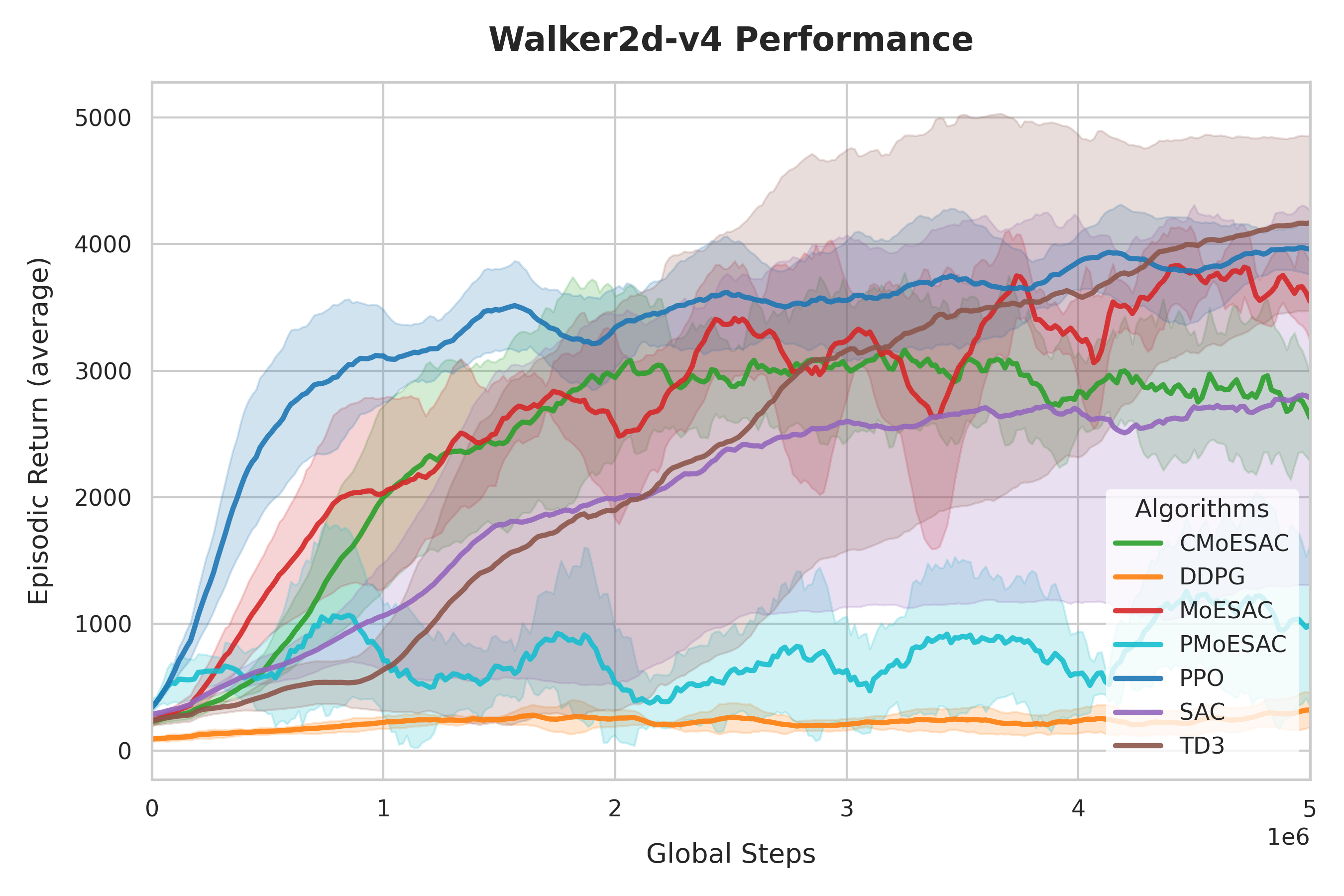}}\
  \vspace{0.3em}

  \caption{Reward curves on five Gymnasium MuJoCo continuous control benchmarks. Number of experts for CMoESAC, MoESAC, PMoESAC is 4. Each expert from CMoESAC and MoESAC contains two layers (dimension of hidden layer is same as MLP in CleanRL SAC). Configuration of PMoESAC's neural network is from its author's own implementation.}
  \label{fig:num_of_experts_4}
\end{figure}

\begin{figure}[H]
  \centering
  \subfloat[]{\includegraphics[width=0.32\columnwidth]{"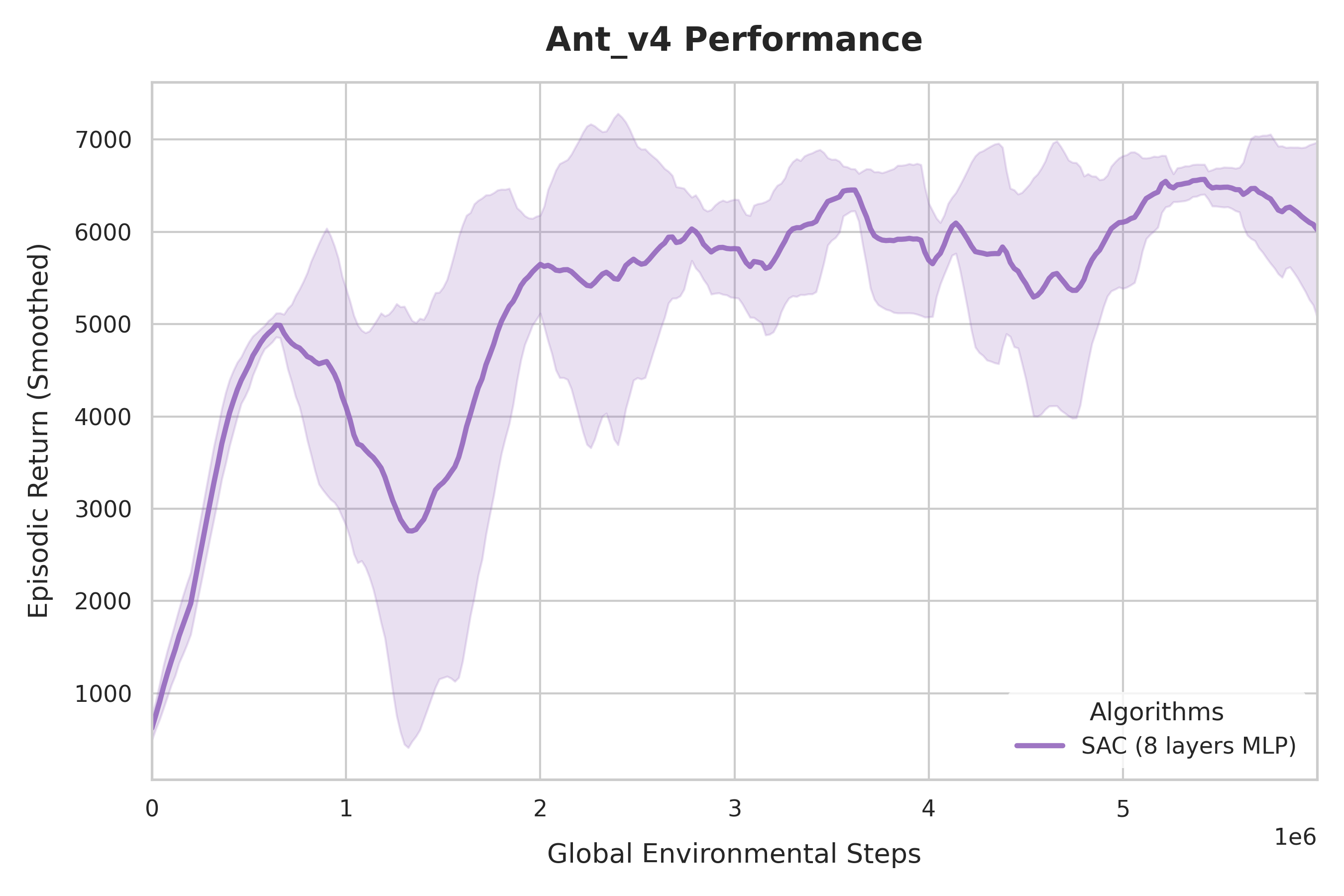"}}\hfill
  \subfloat[]{\includegraphics[width=0.32\columnwidth]{"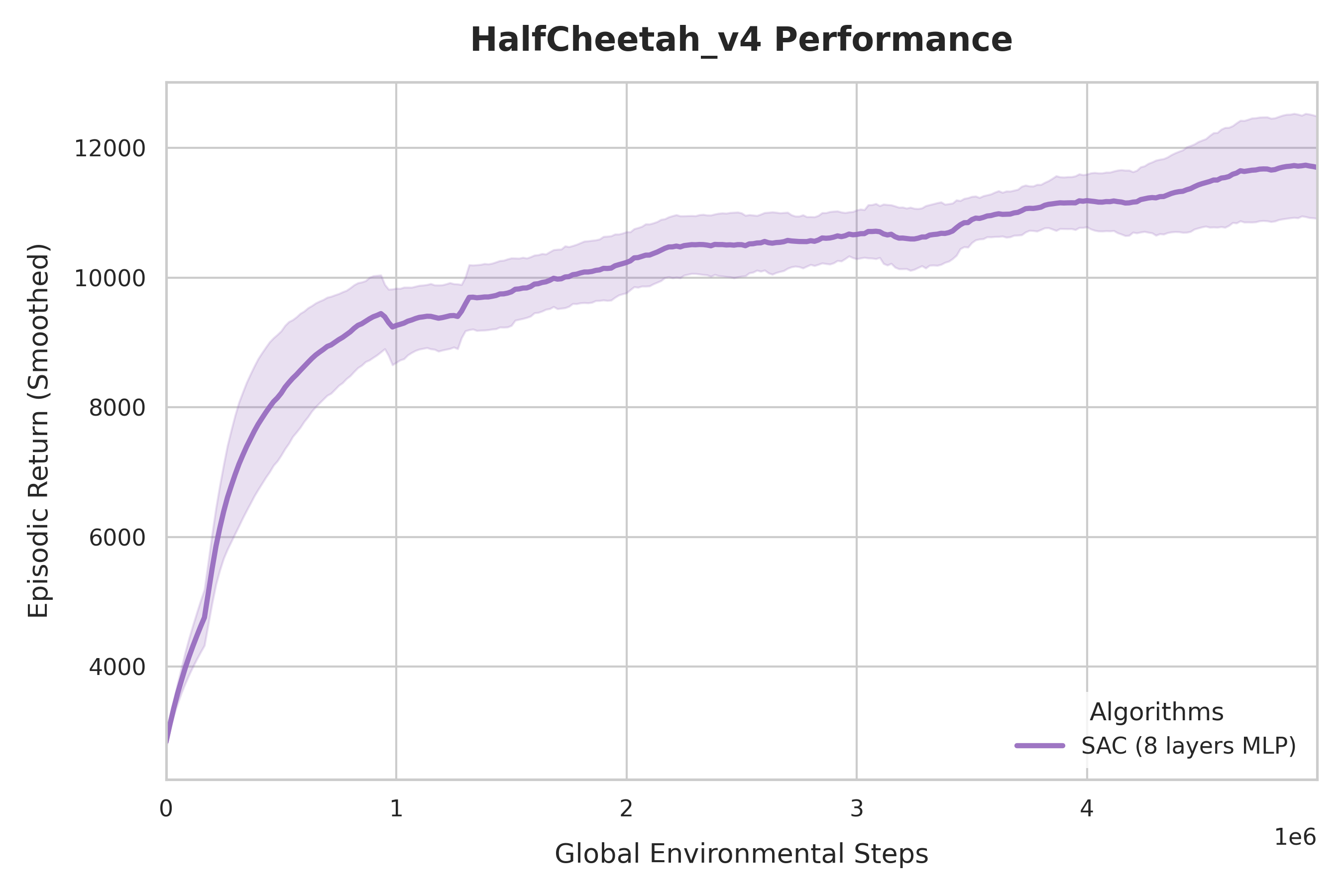"}}\hfill
  \subfloat[]{\includegraphics[width=0.32\columnwidth]{"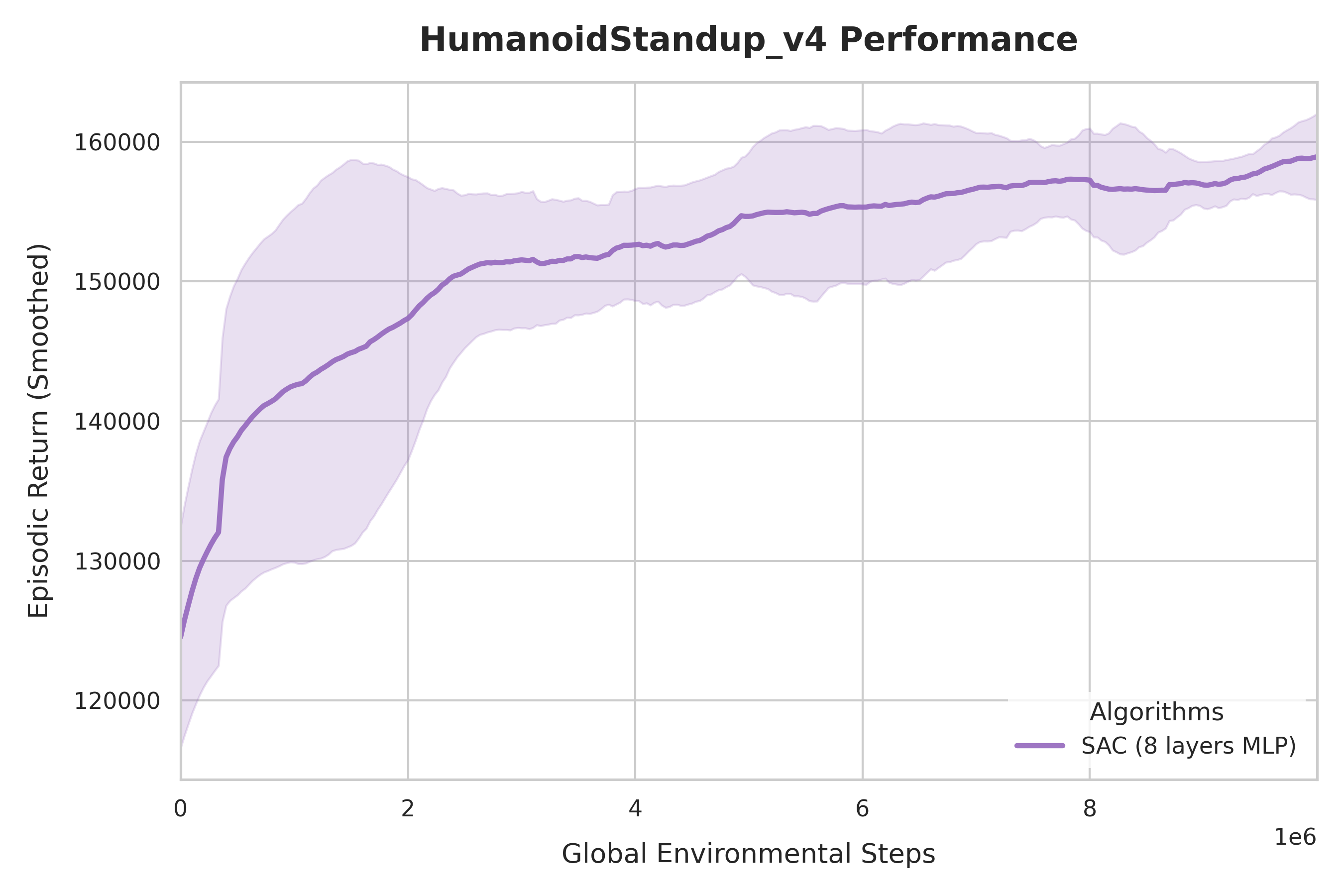"}}\
  \vspace{0.3em} 
  \subfloat[]{\includegraphics[width=0.32\columnwidth]{"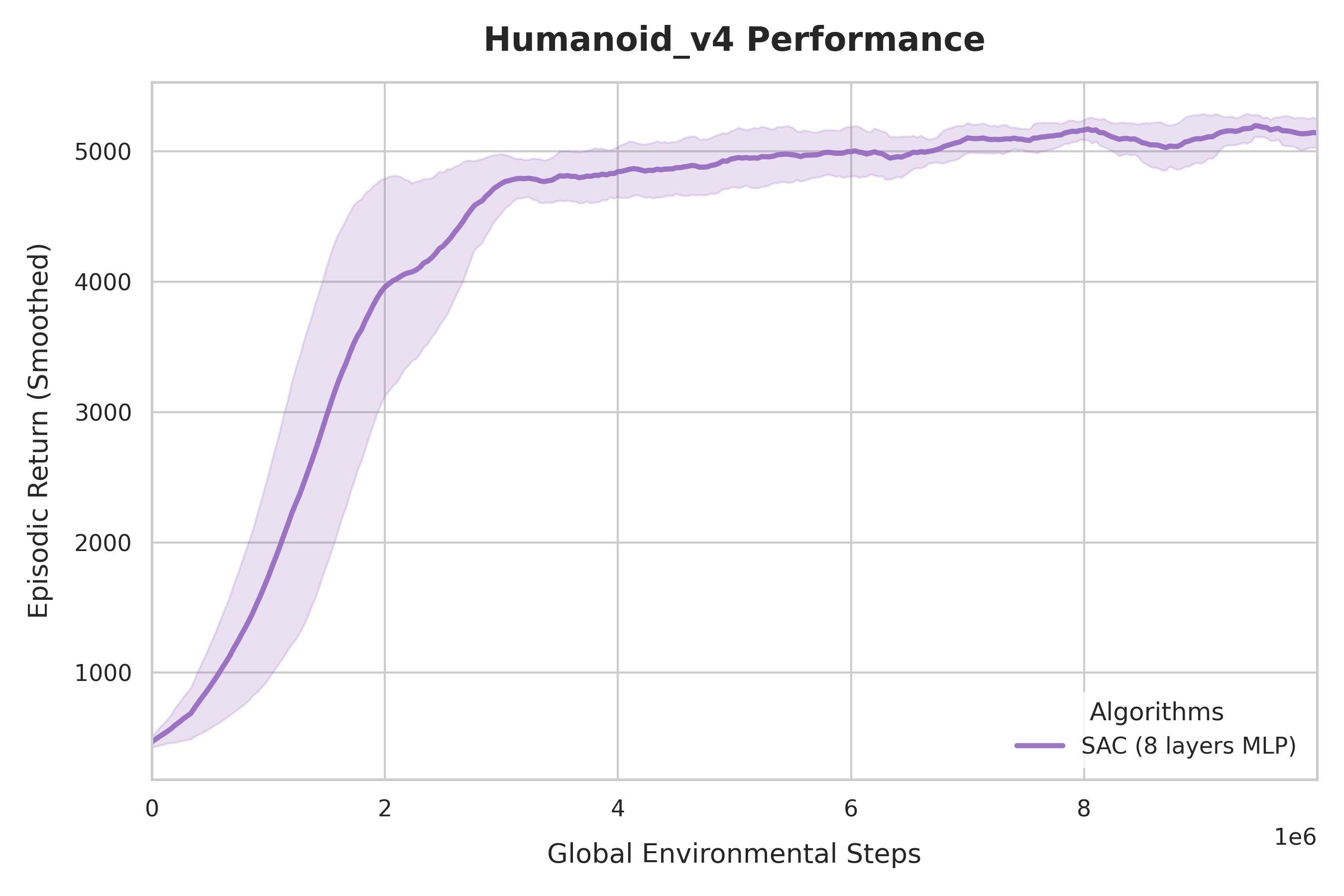"}}\
  \subfloat[]{\includegraphics[width=0.32\columnwidth]{"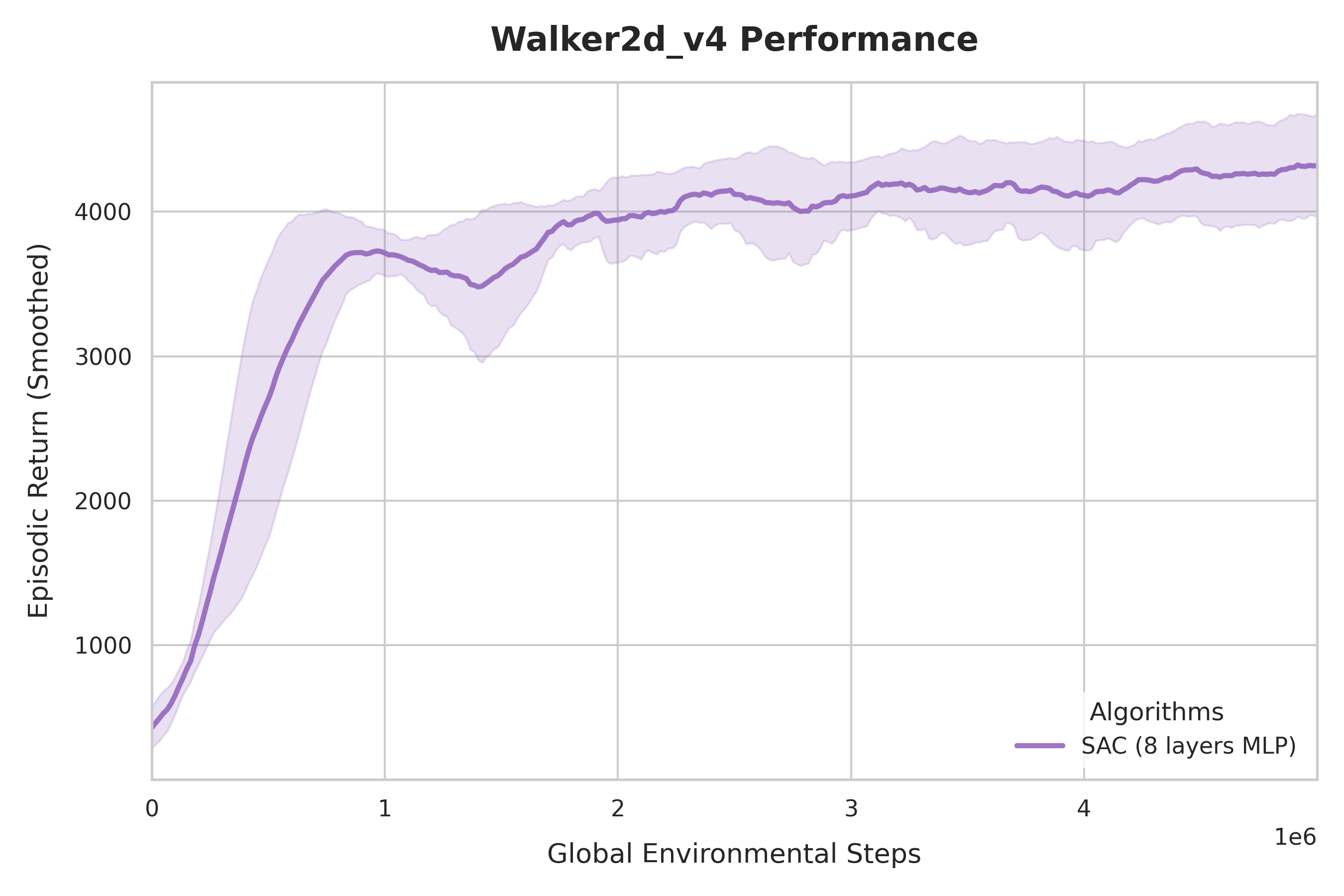"}}\
  \vspace{0.3em}

  \caption{Reward curves of SAC (CleanRL SAC) with 8 layer MLP on five Gymnasium MuJoCo continuous control benchmarks. This experiment is designed to rule out the possibility that CMoESAC's performance is achived by simply increasing parameters of neural network. Because performance of CleanRL SAC with 8 layer MLP degrades as compared with its 2 layer MLP baseline on most complicated continuous control tasks (Humanoid-v4 and HumanoidStandup-v4), thus this empirically demonstrates that improved perfomenace on SAC can't be achieved simply by increasing depth of neural network.}
  \label{fig:SAC_8 layer MLP}
\end{figure}

Figure~\ref{fig:num_of_experts_4} shows that CMoESAC performs comparably to the baselines on easiest task and outperforms them on the harder tasks with obvious margins, in terms of sample efficiency, stability and final performance. Except CMoESAC, standard SAC (with two-layer MLP) consistently achieves superior overall performance, especially on harder tasks. Thus, conventional MoE variants usually degrade rather than improve performance. CMoESAC is the only method that steadily outperforms standard SAC (with two-layer MLP) across all tasks. CMoESAC's configuration in this experiment is detailed in Figure~\ref{fig:num_of_experts_4}. For excluding possibility that CMoESAC's performance is achieved by simply increasing parameters of neural network, a separate experiment for SAC (with eight-layer MLP) is conducted, with the results shown in Figure~\ref{fig:SAC_8 layer MLP}. Performance of SAC with eight-layer MLP obviously degrades as compared with its standard two-layer counterpart. Thus, these two experiments undoubtedly confirm the effectiveness of CMoESAC's spectral routing mechanism on scaling up parameters of neural networks for continuous control tasks as early empirical evidence. To further validate the effectiveness of CMoESAC's spectral routing mechanism, an ablation study on number of experts is conducted. 

\raggedbottom
\subsection{Ablation study}
\begin{figure}[H]
  \centering
  \subfloat[]{\includegraphics[width=0.32\columnwidth]{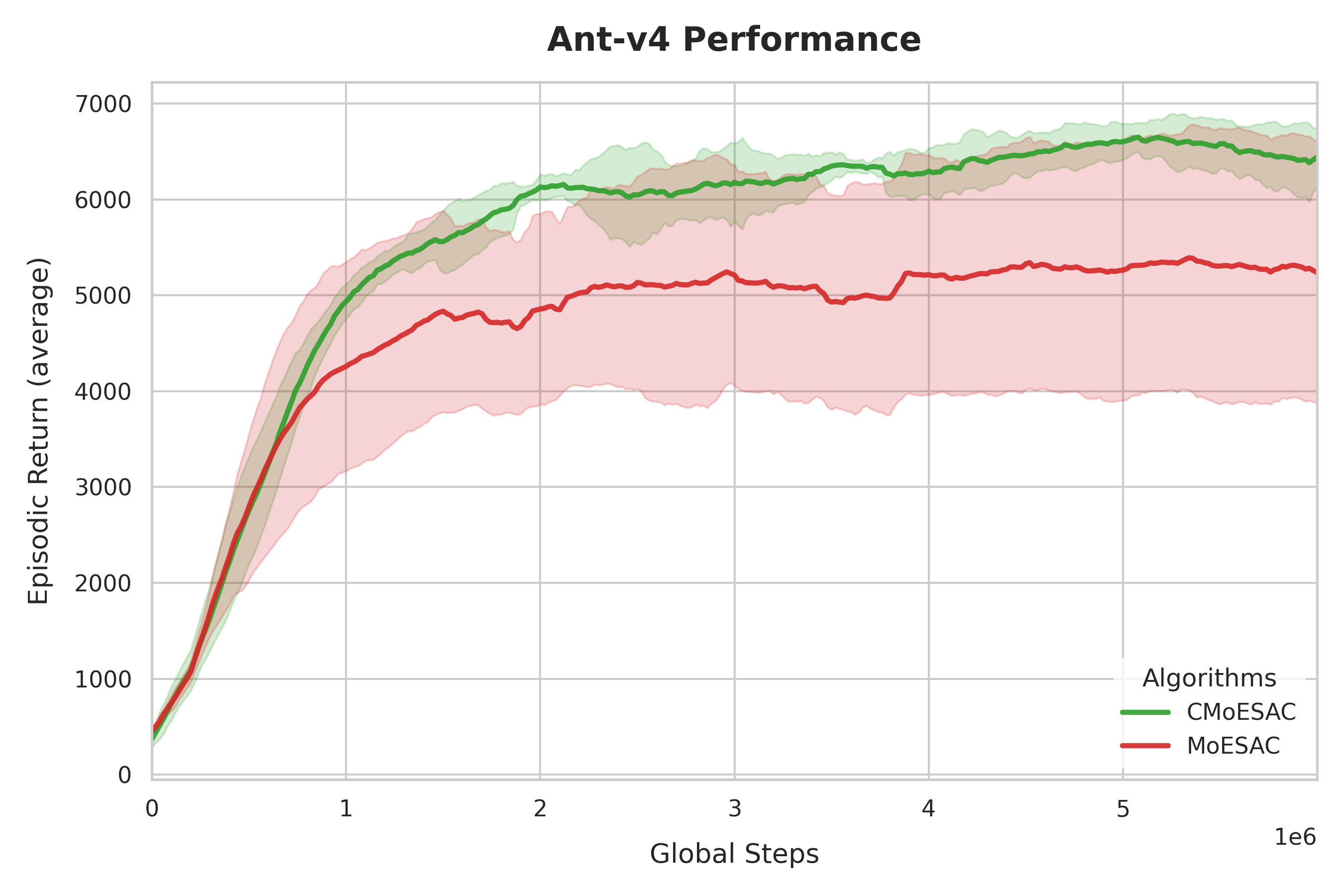}}\hfill
  \subfloat[]{\includegraphics[width=0.32\columnwidth]{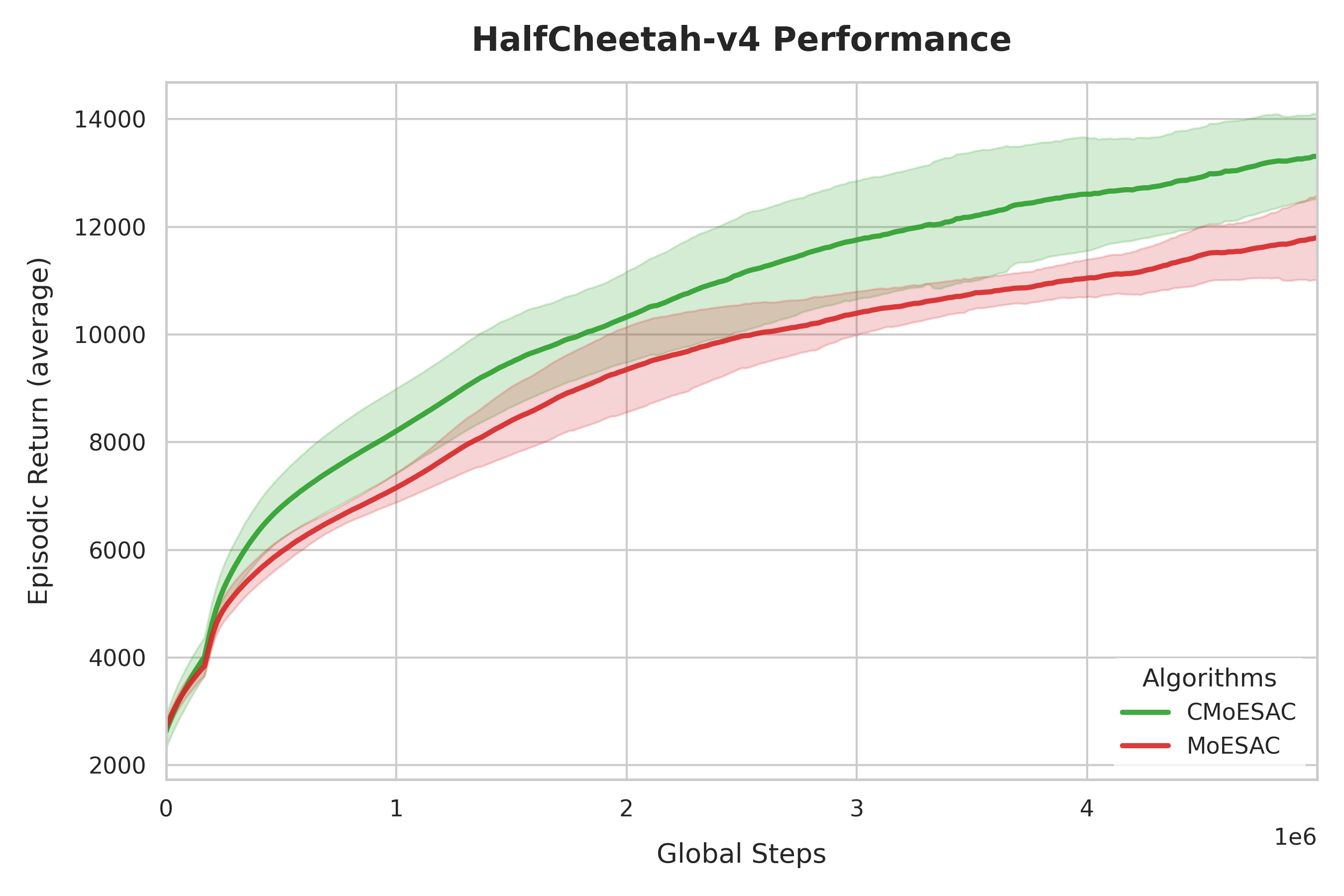}}\hfill
  \subfloat[]{\includegraphics[width=0.32\columnwidth]{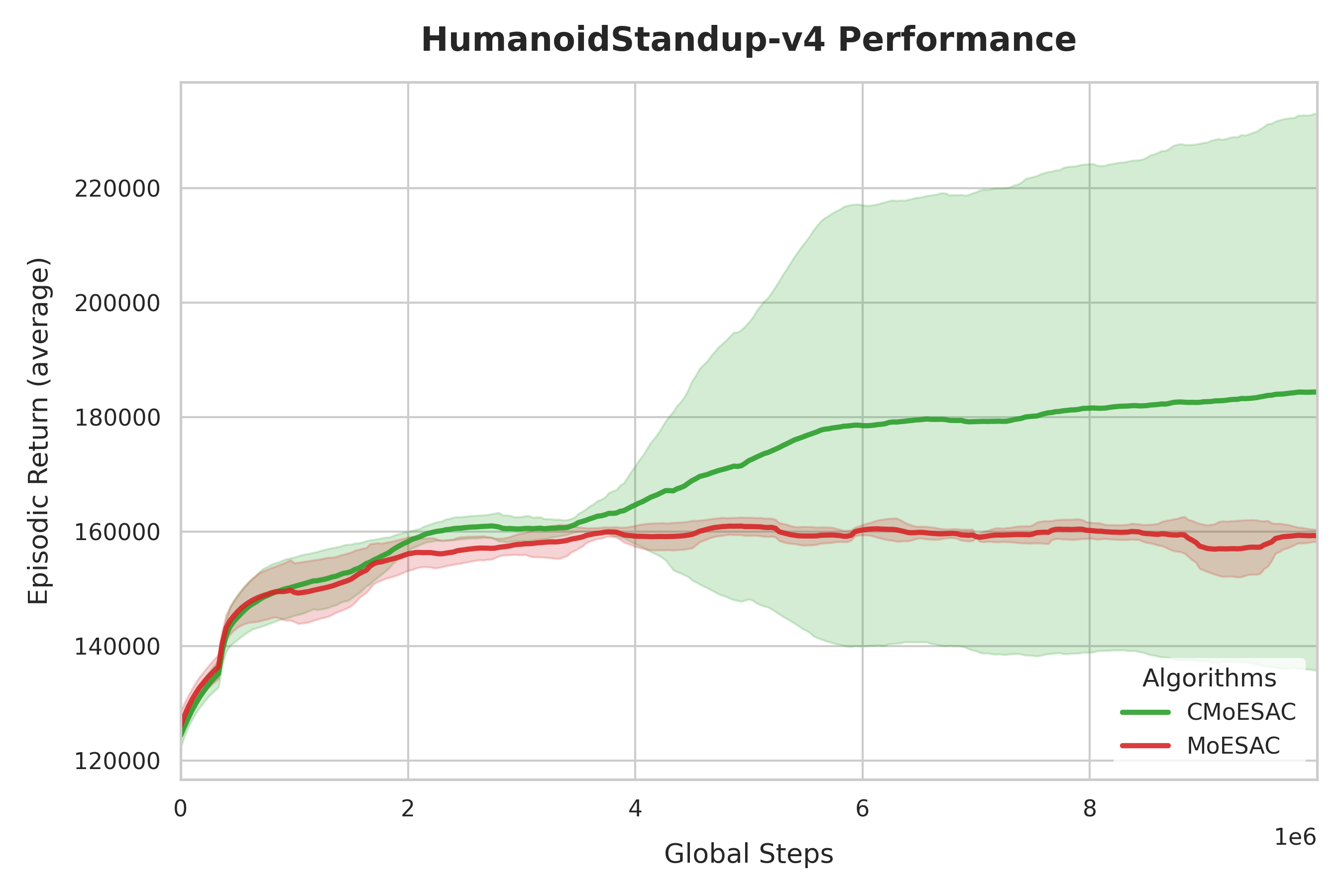}}\
  \vspace{0.3em} 
  \subfloat[]{\includegraphics[width=0.32\columnwidth]{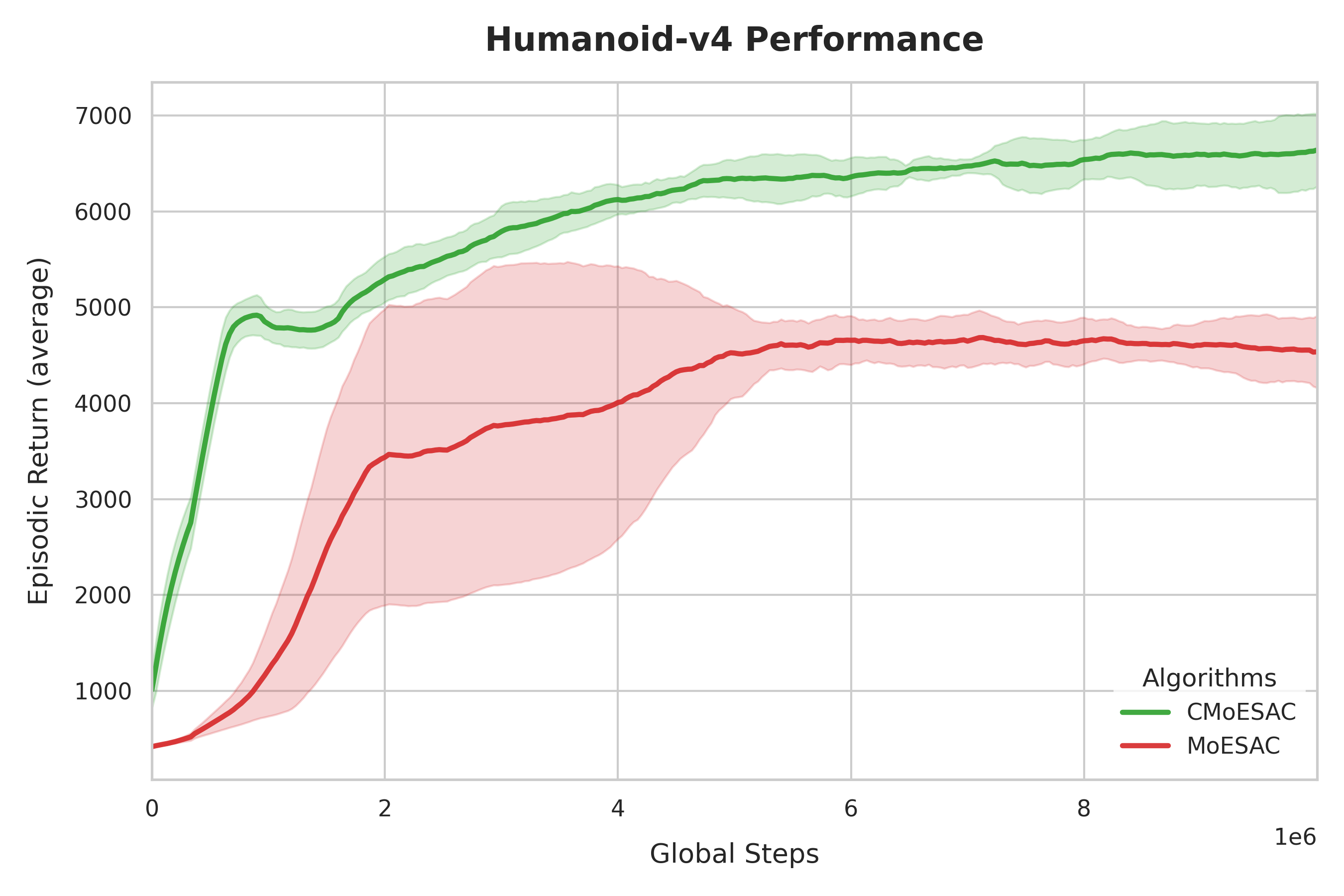}}\
  \subfloat[]{\includegraphics[width=0.32\columnwidth]{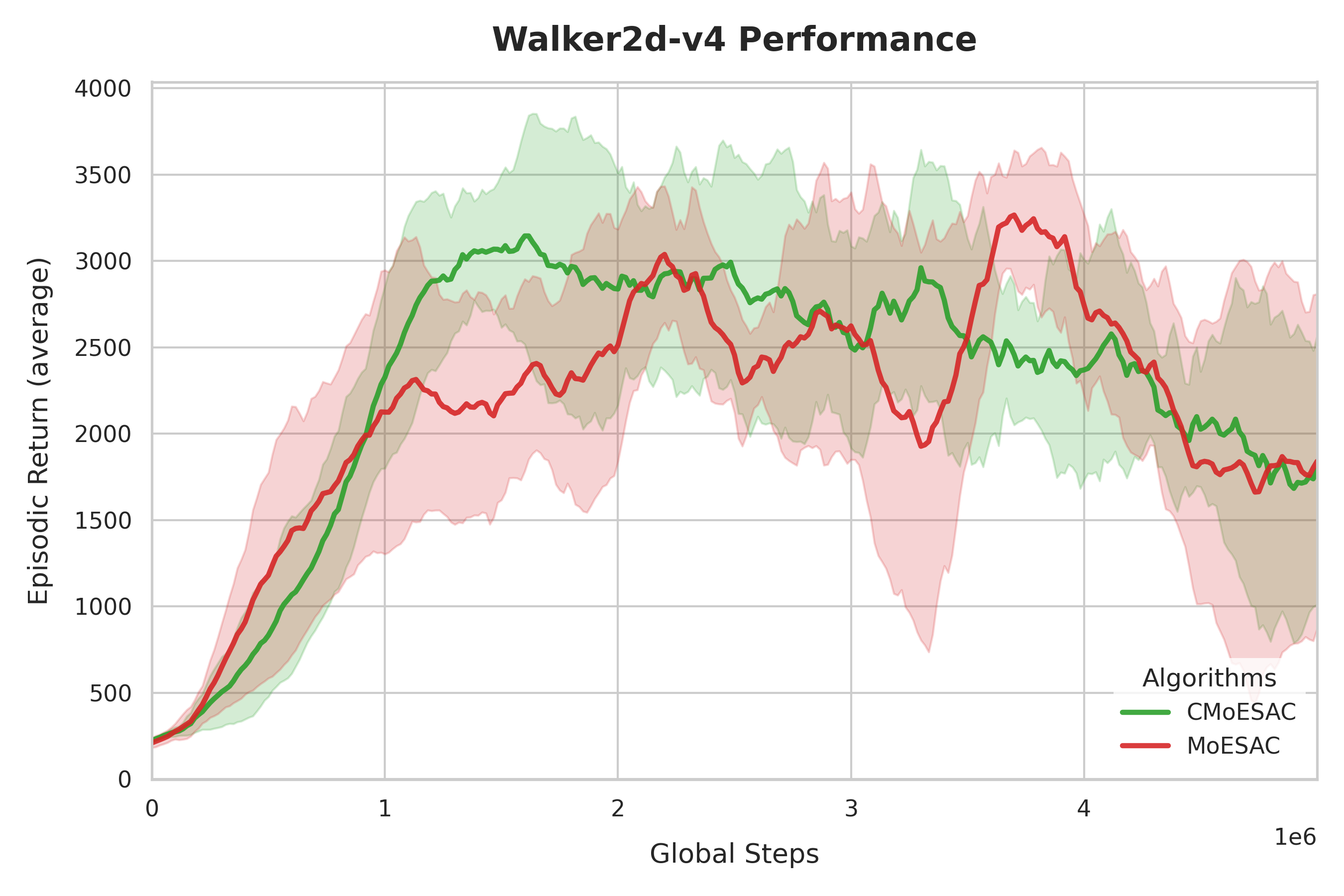}}\
  \vspace{0.3em}

  \caption{Reward curves on five Gymnasium MuJoCo continuous control benchmarks. Number of experts for CMoESAC, MoESAC is 8.}
  \label{fig:num_of_experts_8}
\end{figure}

\begin{figure}[H]
  \centering
  \subfloat[]{\includegraphics[width=0.32\columnwidth]{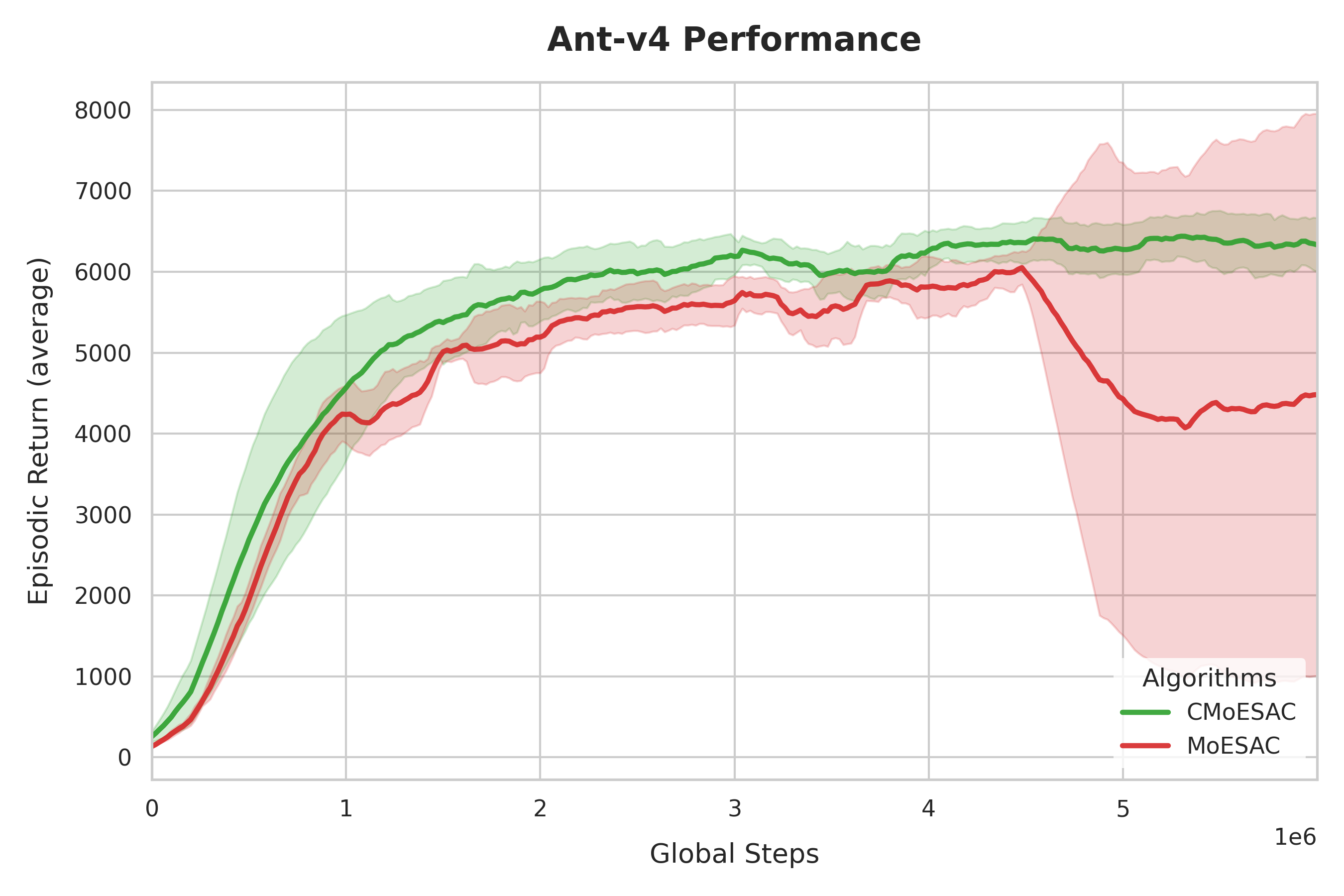}}\hfill
  \subfloat[]{\includegraphics[width=0.32\columnwidth]{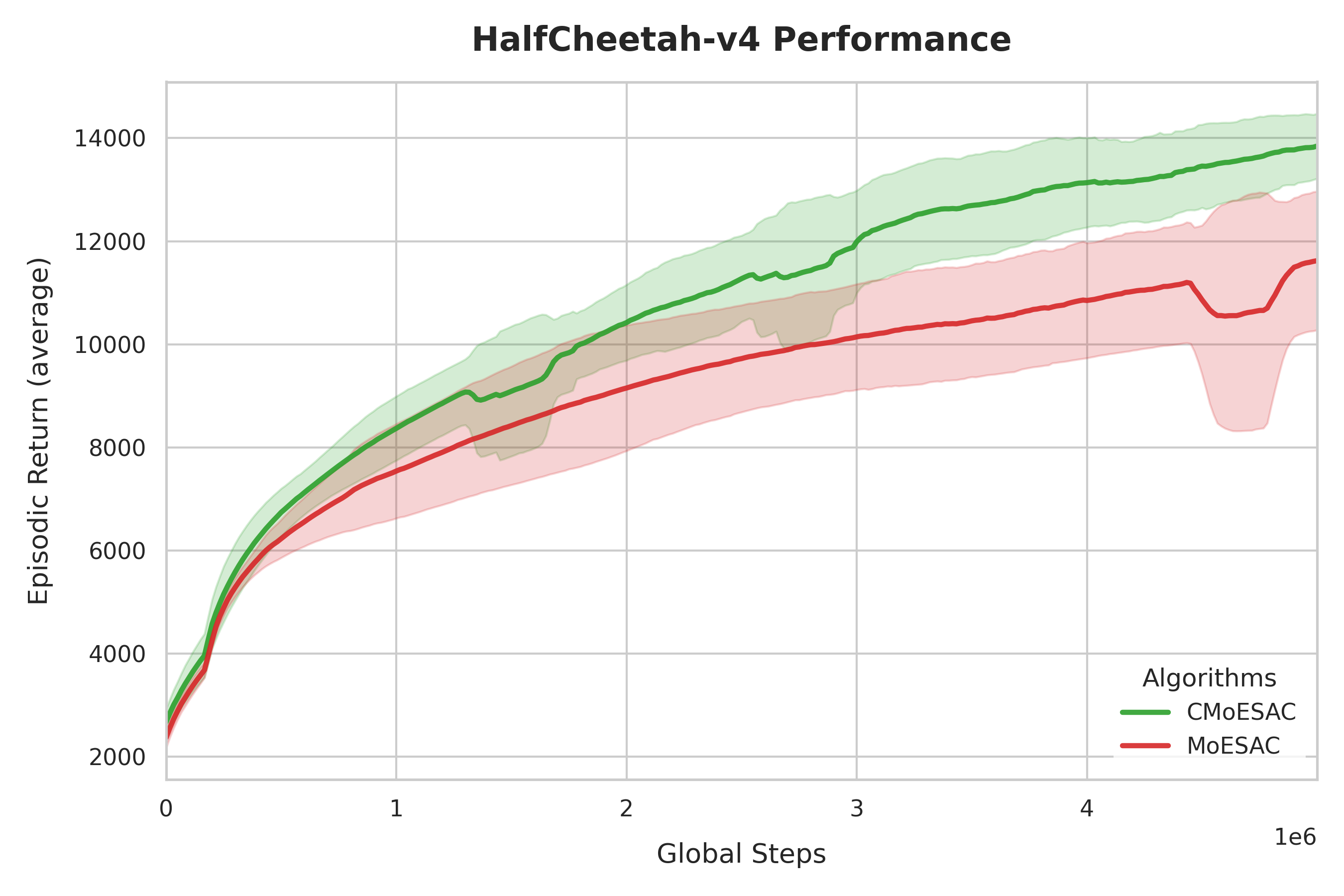}}\hfill
  \subfloat[]{\includegraphics[width=0.32\columnwidth]{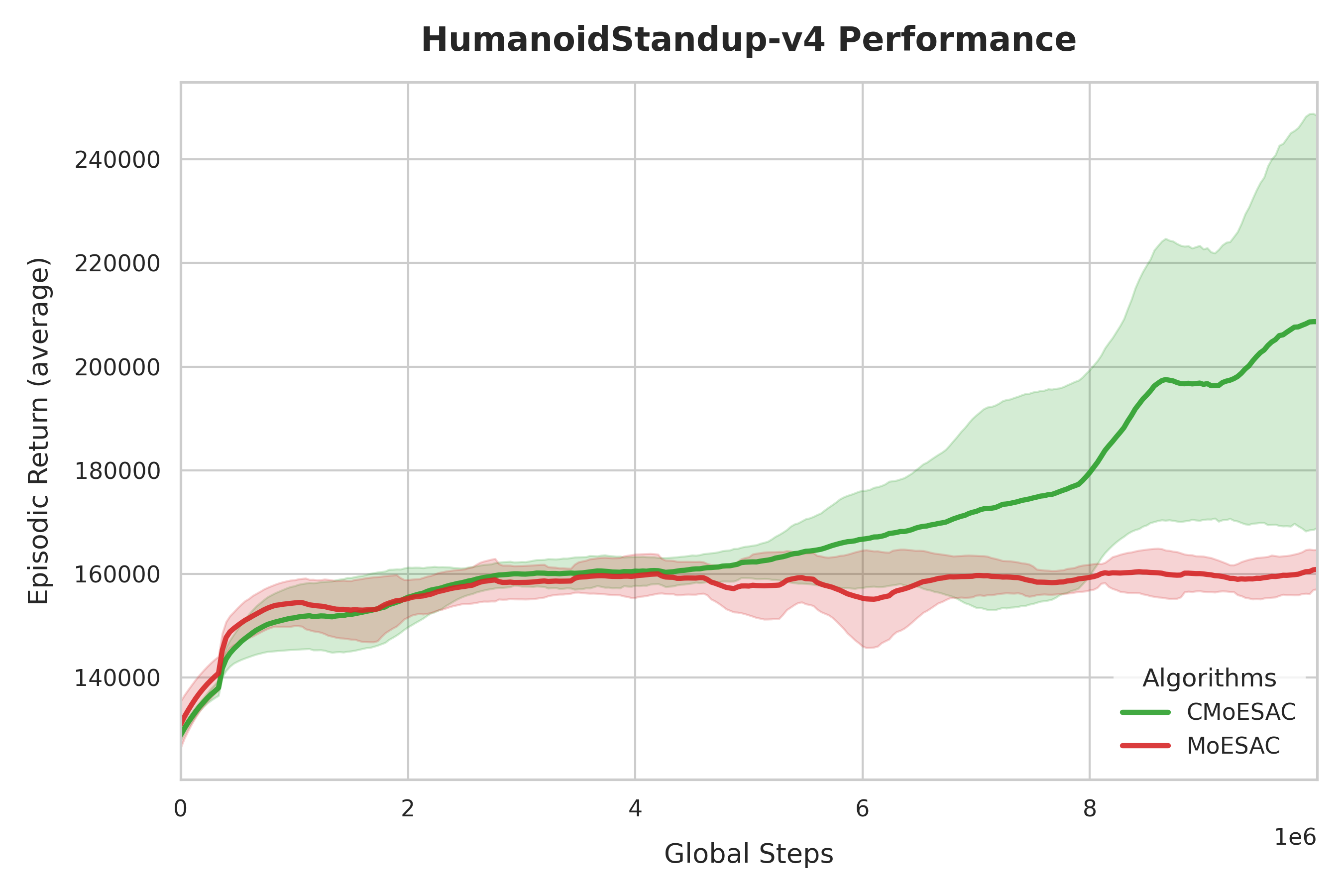}}\
  \vspace{0.3em} 
  \subfloat[]{\includegraphics[width=0.32\columnwidth]{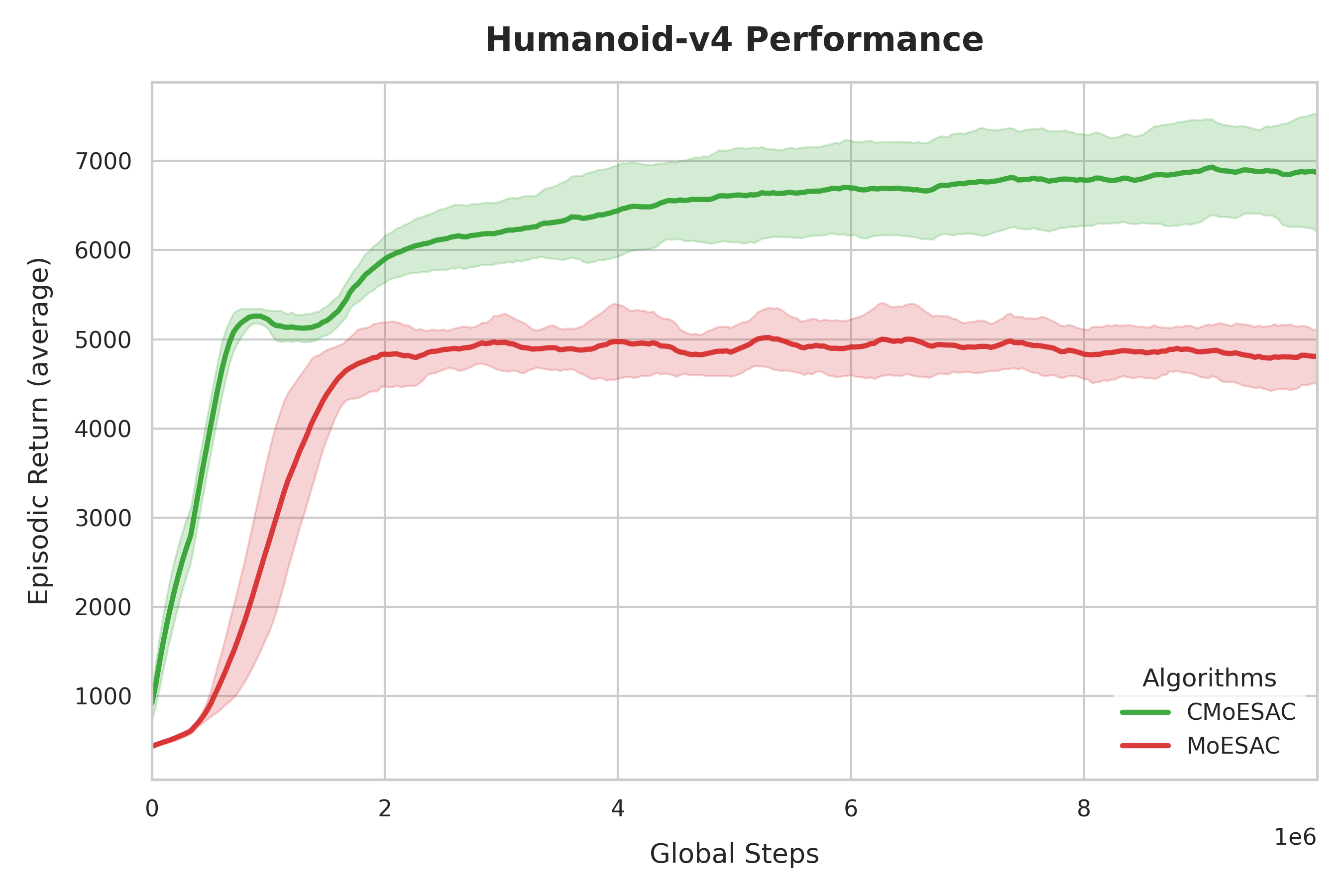}}\
  \subfloat[]{\includegraphics[width=0.32\columnwidth]{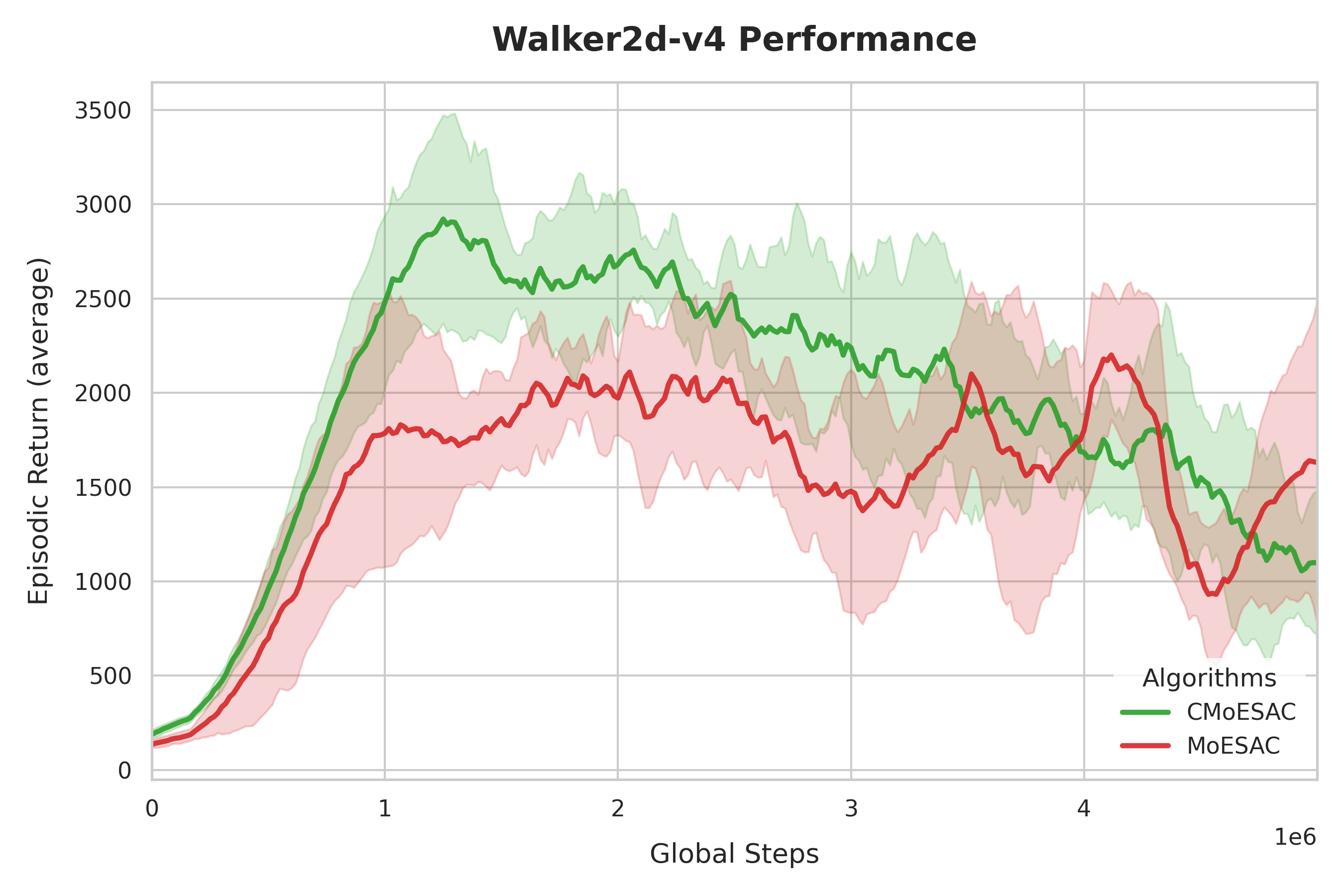}}\
  \vspace{0.3em}

  \caption{Reward curves on five Gymnasium MuJoCo continuous control benchmarks. Number of experts for CMoESAC, MoESAC is 16.}
  \label{fig:num_of_experts_16}
\end{figure}

\begin{figure}[H]
  \centering
  \subfloat[]{\includegraphics[width=0.32\columnwidth]{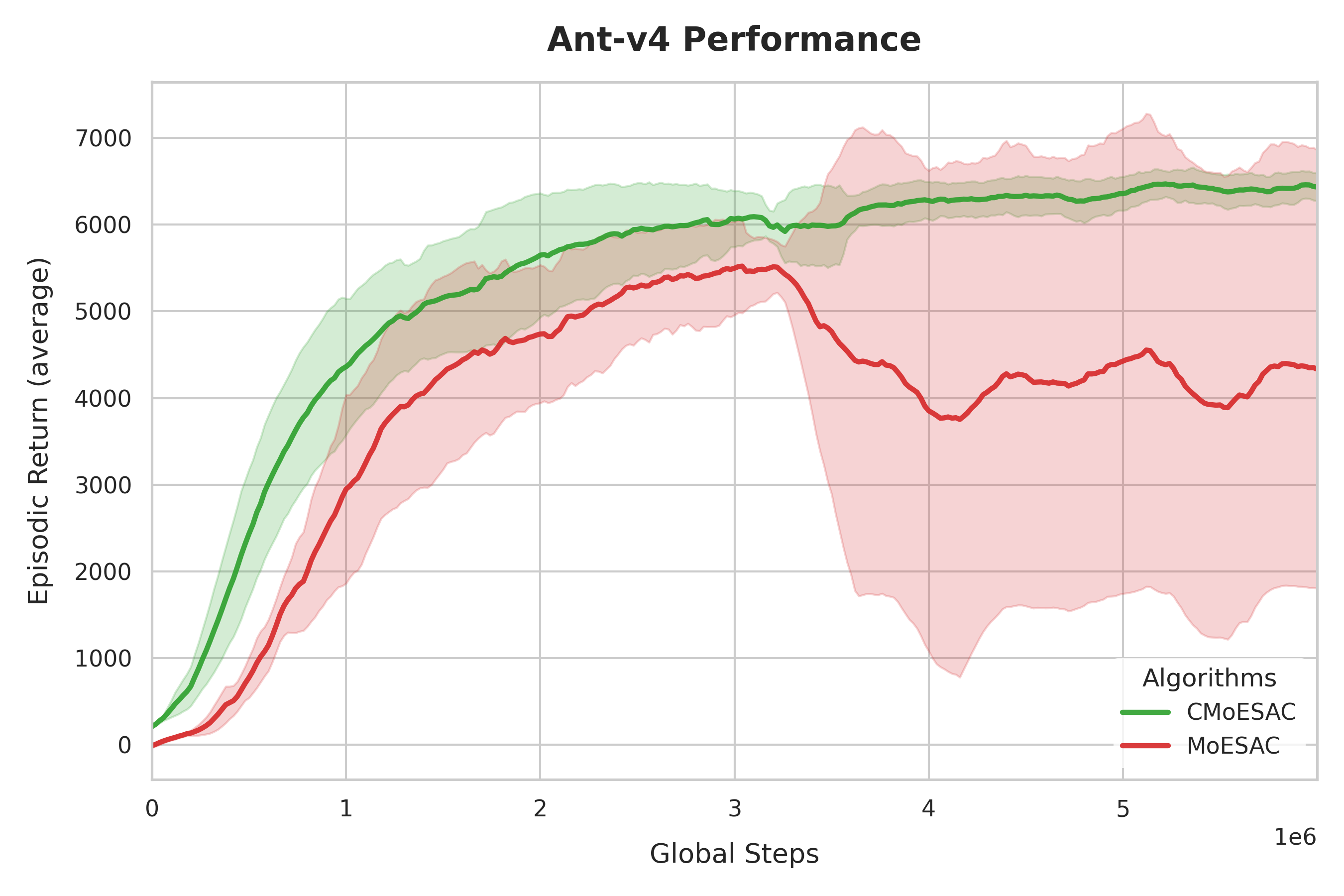}}\hfill
  \subfloat[]{\includegraphics[width=0.32\columnwidth]{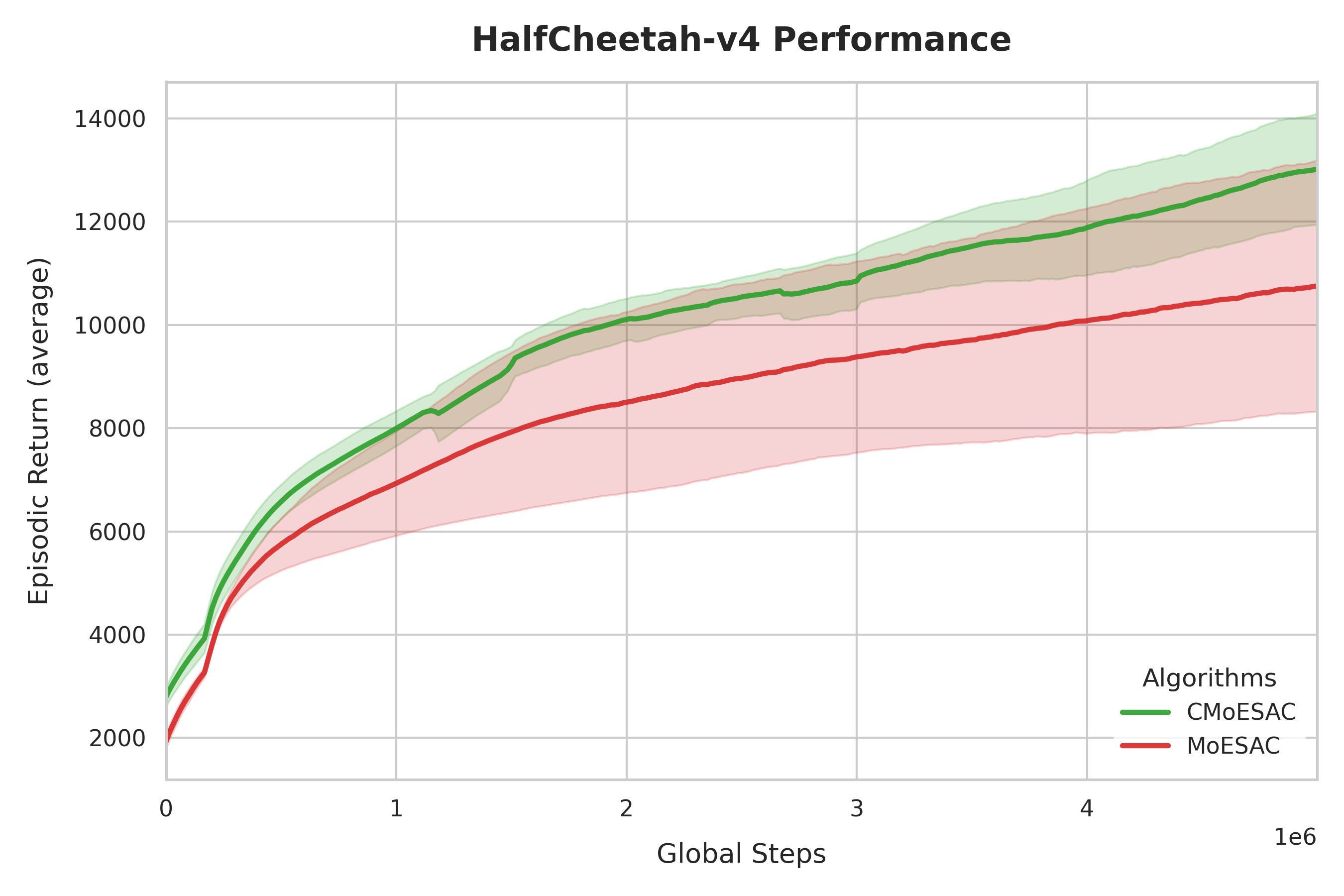}}\hfill
  \subfloat[]{\includegraphics[width=0.32\columnwidth]{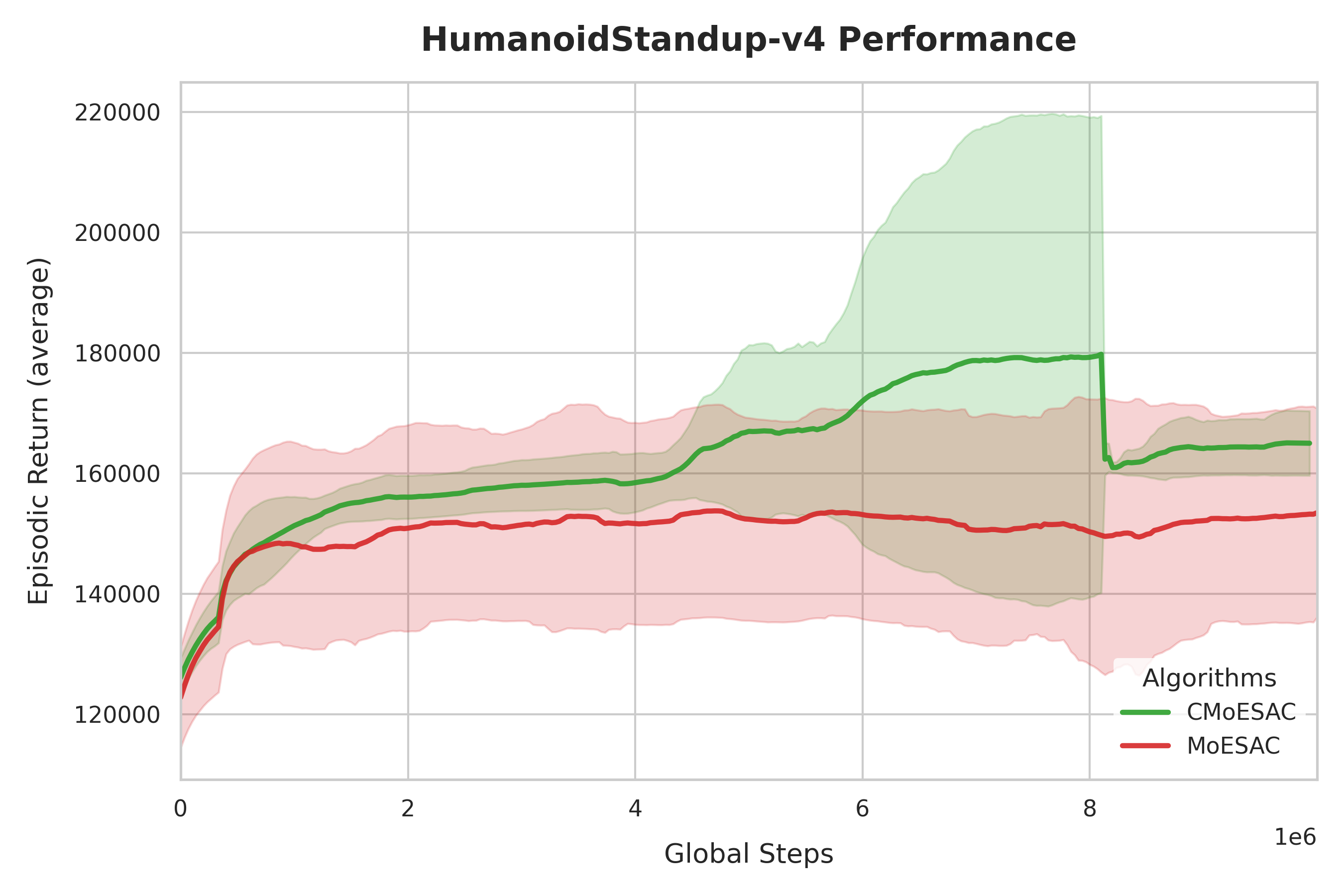}}\
  \vspace{0.3em} 
  \subfloat[]{\includegraphics[width=0.32\columnwidth]{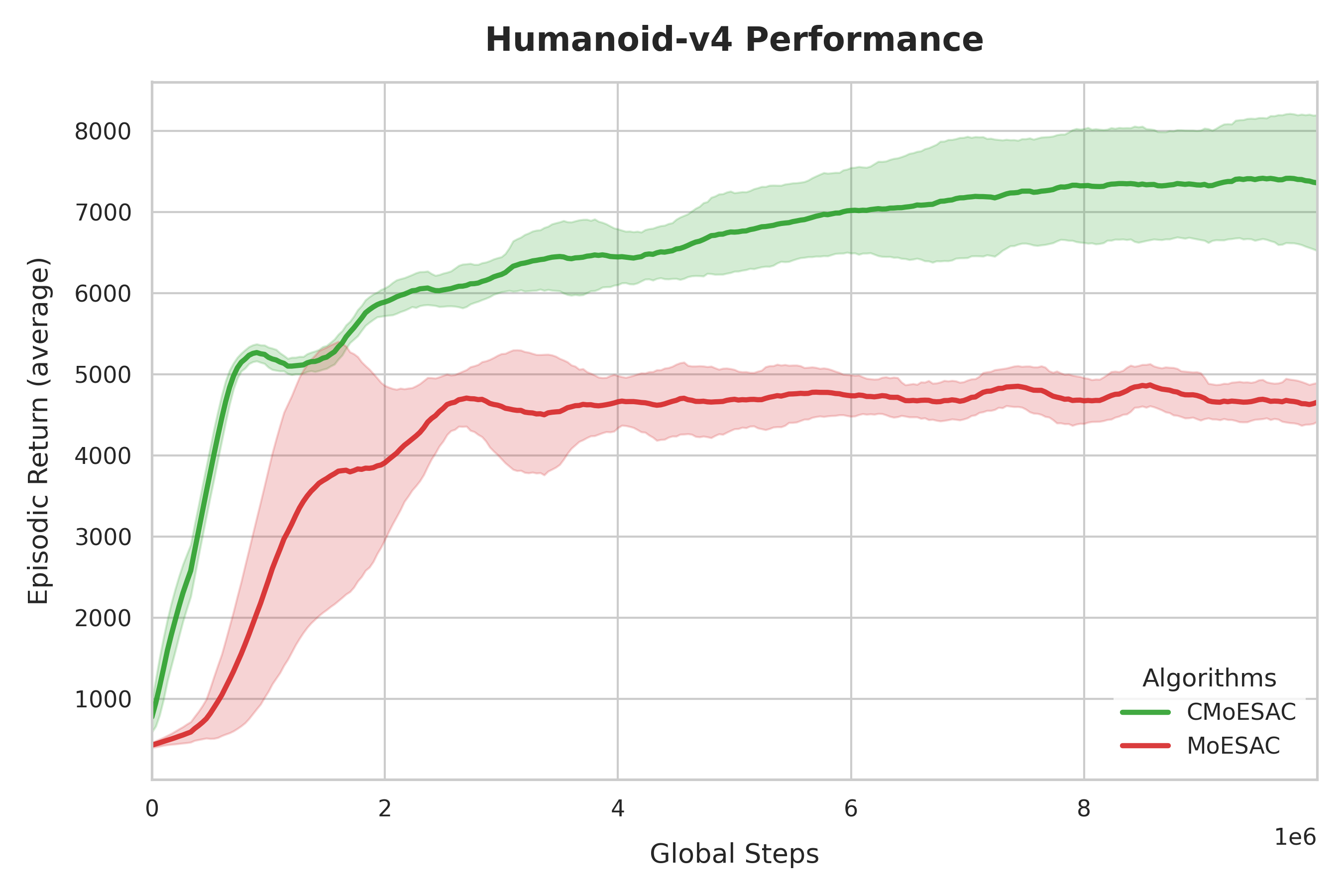}}\
  \subfloat[]{\includegraphics[width=0.32\columnwidth]{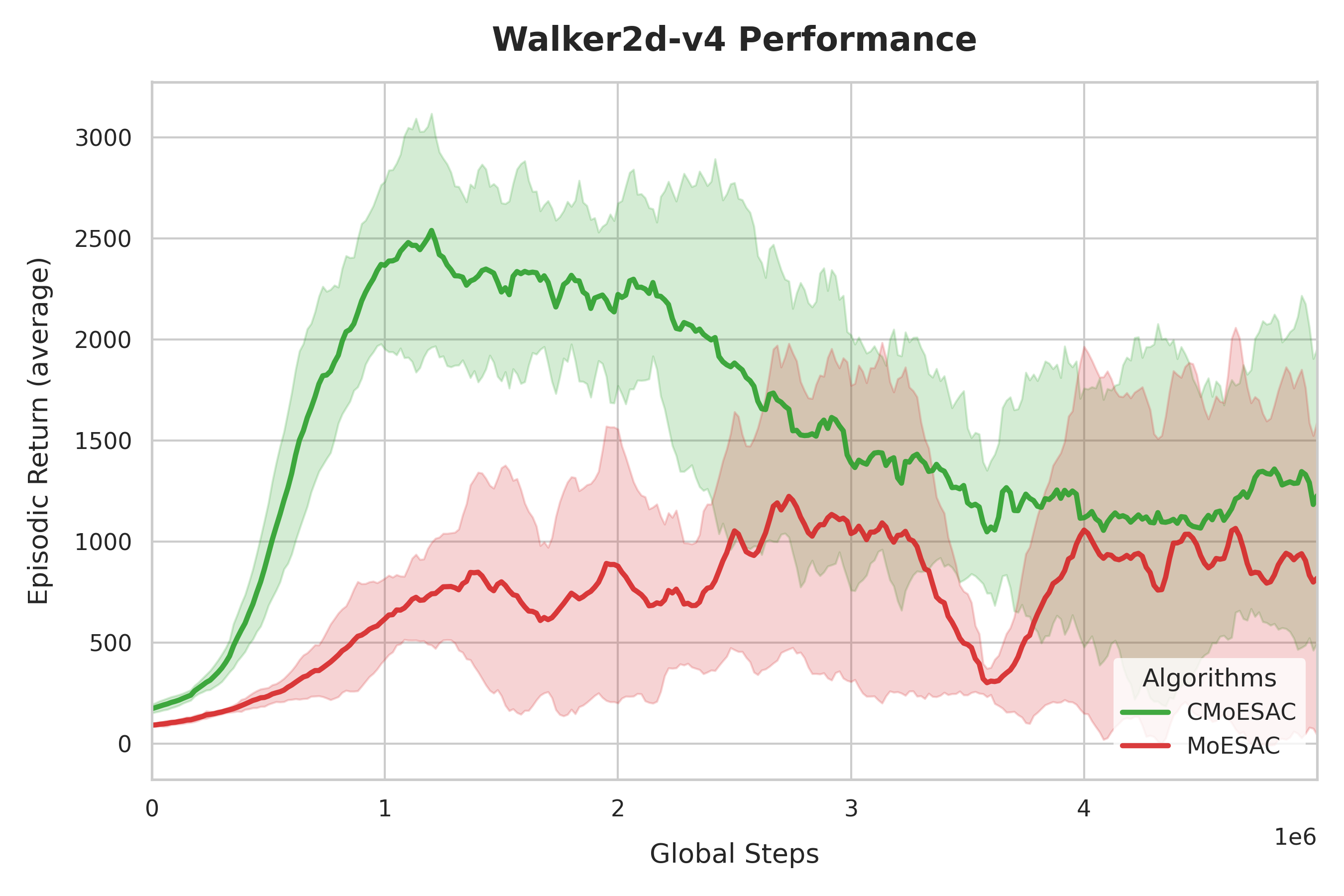}}\
  \vspace{0.3em}

  \caption{Reward curves on five Gymnasium MuJoCo continuous control benchmarks. Number of experts for CMoESAC, MoESAC is 32.}
  \label{fig:num_of_experts_32}
\end{figure}

While the previous results demonstrate the early evidence of CMoESAC's scalability benefits, to evaluate effectiveness of the spectral routing mechanism, an ablation study is conducted across varying numbers of experts (8,16,32). Because standard softmax-gated MoESAC achieved the strongest overall performance among the baseline MoE variants, so it's selected as baseline for ablation study. Specifically, all other architectural hyperparameters and training configurations are kept strictly identical to isolate the effect of expert quantity. As experiment results in Figure~\ref{fig:num_of_experts_8}, Figure~\ref{fig:num_of_experts_16}, Figure~\ref{fig:num_of_experts_32} demonstrate that CMoESAC's performance has hit ceiling on simpler tasks, but achieves further substantial improvement on harder tasks. The upper bound performance of softmax-gated MoESAC on certain simpler tasks can reach higher levels as the number of experts increases, but performance instability degrades its overall performance.

\raggedbottom
\section{Conclusion}
\label{section_Conclusion}
This paper addressed the instability and capacity bottlenecks encountered when scaling neural network for deep reinforcement learning on continuous control tasks. While various LLMs have demonstrated effectiveness of MoE architectures on scaling network capacity while simultaneously enhancing performance, such scaling benefits have not been realized in continuous control. Non-stationary dynamics in continuous control's environments destabilizes conventional gating mechanisms, leading to routing collapse. This work introduces quantum-inspired Contrastive Mixture-of-Experts (CMoE) as a general purpose deep neural network with a spectral routing mechanism. The formulation of CMoE is integrated with essential concepts from quantum mechanics. Thus, this work establishes connection between deep learning and quantum mechanics under general MoE framework.
\looseness=-1
Empirical evaluations across Gymnasium MuJoCo continuous-control benchmarks demonstrated that while scaling MLP or conventional MoEs often leads to severe performance degradation and training instability, CMoE consistently improves performance. Ablation studies across varying expert counts further confirmed that CMoE achieves substantial performance gains on complex tasks without compromising training stability. Collectively, these results offer solid early empirical validation that spectral routing serves as an essential foundation for large-scale policy networks.

Future research directions will explore extending the quantum-inspired CMoE to other domains, like visual continuous control and multi-task reinforcement learning.


\bibliographystyle{IEEEtran}
\bibliography{references}

\begin{thebibliography}{10}
\providecommand{\url}[1]{#1}
\csname url@samestyle\endcsname
\providecommand{\newblock}{\relax}
\providecommand{\bibinfo}[2]{#2}
\providecommand{\BIBentrySTDinterwordspacing}{\spaceskip=0pt\relax}
\providecommand{\BIBentryALTinterwordstretchfactor}{4}
\providecommand{\BIBentryALTinterwordspacing}{\spaceskip=\fontdimen2\font plus
\BIBentryALTinterwordstretchfactor\fontdimen3\font minus
  \fontdimen4\font\relax}
\providecommand{\BIBforeignlanguage}[2]{{%
\expandafter\ifx\csname l@#1\endcsname\relax
\typeout{** WARNING: IEEEtran.bst: No hyphenation pattern has been}%
\typeout{** loaded for the language `#1'. Using the pattern for}%
\typeout{** the default language instead.}%
\else
\language=\csname l@#1\endcsname
\fi
#2}}
\providecommand{\BIBdecl}{\relax}
\BIBdecl

\bibitem{ref73}
I.~Szita, ``Reinforcement learning in games,'' in \emph{Reinforcement Learning:
  State-of-the-art}.\hskip 1em plus 0.5em minus 0.4em\relax Springer, 2012, pp.
  539--577.

\bibitem{ref72}
J.~Kober, J.~A. Bagnell, and J.~Peters, ``Reinforcement learning in robotics: A
  survey,'' \emph{The International Journal of Robotics Research}, vol.~32,
  no.~11, pp. 1238--1274, 2013.

\bibitem{ref74}
B.~R. Kiran, I.~Sobh, V.~Talpaert, P.~Mannion, A.~A. Al~Sallab, S.~Yogamani,
  and P.~P{\'e}rez, ``Deep reinforcement learning for autonomous driving: A
  survey,'' \emph{IEEE transactions on intelligent transportation systems},
  vol.~23, no.~6, pp. 4909--4926, 2021.

\bibitem{ref40}
J.~Obando-Ceron, G.~Sokar, T.~Willi, C.~Lyle, J.~Farebrother, J.~Foerster,
  K.~Dziugaite, D.~Precup, and P.~S. Castro, ``Mixtures of experts unlock
  parameter scaling for deep rl,'' in \emph{Proceedings of the 41st
  International Conference on Machine Learning}, ser. ICML'24.\hskip 1em plus
  0.5em minus 0.4em\relax JMLR.org, 2024.

\bibitem{ref49}
K.~Doya, K.~Samejima, K.-i. Katagiri, and M.~Kawato, ``Multiple model-based
  reinforcement learning,'' \emph{Neural computation}, vol.~14, no.~6, pp.
  1347--1369, 2002.

\bibitem{ref27}
T.~Willi, J.~Obando-Ceron, J.~Foerster, K.~Dziugaite, and P.~S. Castro,
  ``Mixture of experts in a mixture of rl settings,'' \emph{arXiv preprint
  arXiv:2406.18420}, 2024.

\bibitem{ref2}
R.~A. Jacobs, M.~I. Jordan, S.~J. Nowlan, and G.~E. Hinton, ``Adaptive mixtures
  of local experts,'' \emph{Neural computation}, vol.~3, no.~1, pp. 79--87,
  1991.

\bibitem{ref3}
M.~I. Jordan and R.~A. Jacobs, ``Hierarchical mixtures of experts and the em
  algorithm,'' \emph{Neural computation}, vol.~6, no.~2, pp. 181--214, 1994.

\bibitem{ref4}
W.~Fedus, B.~Zoph, and N.~Shazeer, ``Switch transformers: Scaling to trillion
  parameter models with simple and efficient sparsity,'' \emph{Journal of
  Machine Learning Research}, vol.~23, no. 120, pp. 1--39, 2022.

\bibitem{ref5}
N.~Shazeer, A.~Mirhoseini, K.~Maziarz, A.~Davis, Q.~Le, G.~Hinton, and J.~Dean,
  ``Outrageously large neural networks: The sparsely-gated mixture-of-experts
  layer,'' \emph{arXiv preprint arXiv:1701.06538}, 2017.

\bibitem{ref6}
C.~Riquelme, J.~Puigcerver, B.~Mustafa, M.~Neumann, R.~Jenatton,
  A.~Susano~Pinto, D.~Keysers, and N.~Houlsby, ``Scaling vision with sparse
  mixture of experts,'' \emph{Advances in neural information processing
  systems}, vol.~34, pp. 8583--8595, 2021.

\bibitem{ref8}
Z.~Fan, R.~Sarkar, Z.~Jiang, T.~Chen, K.~Zou, Y.~Cheng, C.~Hao, Z.~Wang
  \emph{et~al.}, ``M$^3$vit: Mixture-of-experts vision transformer for
  efficient multi-task learning with model-accelerator co-design,''
  \emph{Advances in Neural Information Processing Systems}, vol.~35, pp.
  28\,441--28\,457, 2022.

\bibitem{ref12}
B.~Li, Y.~Shen, J.~Yang, Y.~Wang, J.~Ren, T.~Che, J.~Zhang, and Z.~Liu,
  ``Sparse mixture-of-experts are domain generalizable learners,'' \emph{arXiv
  preprint arXiv:2206.04046}, 2022.

\bibitem{ref13}
Z.~Chi, L.~Dong, S.~Huang, D.~Dai, S.~Ma, B.~Patra, S.~Singhal, P.~Bajaj,
  X.~Song, X.-L. Mao \emph{et~al.}, ``On the representation collapse of sparse
  mixture of experts,'' \emph{Advances in Neural Information Processing
  Systems}, vol.~35, pp. 34\,600--34\,613, 2022.

\bibitem{ref14}
H.~Nguyen, P.~Akbarian~Saravi, T.~Pham, T.~T. Nguyen~Vu, S.~Zhang, and N.~Ho,
  ``Statistical advantages of perturbing cosine router in mixture of experts,''
  in \emph{International Conference on Learning Representations}, vol. 2025,
  2025, pp. 95\,812--95\,844.

\bibitem{ref15}
L.~Xu, M.~Jordan, and G.~E. Hinton, ``An alternative model for mixtures of
  experts,'' \emph{Advances in neural information processing systems}, vol.~7,
  1994.

\bibitem{ref16}
J.~Puigcerver, C.~Riquelme~Ruiz, B.~Mustafa, and N.~Houlsby, ``From sparse to
  soft mixtures of experts,'' in \emph{International Conference on Learning
  Representations}, vol. 2024, 2024, pp. 28\,435--28\,445.

\bibitem{ref10}
D.~Lepikhin, H.~Lee, Y.~Xu, D.~Chen, O.~Firat, Y.~Huang, M.~Krikun, N.~Shazeer,
  and Z.~Chen, ``Gshard: Scaling giant models with conditional computation and
  automatic sharding,'' \emph{arXiv preprint arXiv:2006.16668}, 2020.

\bibitem{ref9}
N.~Du, Y.~Huang, A.~M. Dai, S.~Tong, D.~Lepikhin, Y.~Xu, M.~Krikun, Y.~Zhou,
  A.~W. Yu, O.~Firat \emph{et~al.}, ``Glam: Efficient scaling of language
  models with mixture-of-experts,'' in \emph{International conference on
  machine learning}.\hskip 1em plus 0.5em minus 0.4em\relax PMLR, 2022, pp.
  5547--5569.

\bibitem{ref19}
S.~Rajbhandari, C.~Li, Z.~Yao, M.~Zhang, R.~Y. Aminabadi, A.~A. Awan,
  J.~Rasley, and Y.~He, ``Deepspeed-moe: Advancing mixture-of-experts inference
  and training to power next-generation ai scale,'' in \emph{International
  conference on machine learning}.\hskip 1em plus 0.5em minus 0.4em\relax PMLR,
  2022, pp. 18\,332--18\,346.

\bibitem{ref11}
A.~Q. Jiang, A.~Sablayrolles, A.~Roux, A.~Mensch, B.~Savary, C.~Bamford, D.~S.
  Chaplot, D.~d.~l. Casas, E.~B. Hanna, F.~Bressand \emph{et~al.}, ``Mixtral of
  experts,'' \emph{arXiv preprint arXiv:2401.04088}, 2024.

\bibitem{ref58}
F.~Xue, Z.~Zheng, Y.~Fu, J.~Ni, Z.~Zheng, W.~Zhou, and Y.~You, ``Openmoe: an
  early effort on open mixture-of-experts language models,'' in
  \emph{Proceedings of the 41st International Conference on Machine Learning},
  ser. ICML'24.\hskip 1em plus 0.5em minus 0.4em\relax JMLR.org, 2024.

\bibitem{ref51}
A.~Yang, A.~Li, B.~Yang, B.~Zhang, B.~Hui, B.~Zheng, B.~Yu, C.~Gao, C.~Huang,
  C.~Lv \emph{et~al.}, ``Qwen3 technical report,'' \emph{arXiv preprint
  arXiv:2505.09388}, 2025.

\bibitem{ref52}
T.~Wei, B.~Zhu, L.~Zhao, C.~Cheng, B.~Li, W.~L{\"u}, P.~Cheng, J.~Zhang,
  X.~Zhang, L.~Zeng \emph{et~al.}, ``Skywork-moe: A deep dive into training
  techniques for mixture-of-experts language models,'' \emph{arXiv preprint
  arXiv:2406.06563}, 2024.

\bibitem{ref55}
T.~Zhu, X.~Qu, D.~Dong, J.~Ruan, J.~Tong, C.~He, and Y.~Cheng, ``Llama-moe:
  Building mixture-of-experts from llama with continual pre-training,'' in
  \emph{Proceedings of the 2024 conference on empirical methods in natural
  language processing}, 2024, pp. 15\,913--15\,923.

\bibitem{ref56}
X.~Qu, D.~Dong, X.~Hu, T.~Zhu, W.~Sun, and Y.~Cheng, ``Llama-moe v2: Exploring
  sparsity of llama from perspective of mixture-of-experts with
  post-training,'' \emph{arXiv preprint arXiv:2411.15708}, 2024.

\bibitem{ref57}
A.~Vavre, E.~He, D.~Liu, Z.~Yan, J.~Yang, N.~Tajbakhsh, and A.~Aithal, ``Llama
  3 meets moe: Efficient upcycling,'' \emph{arXiv preprint arXiv:2412.09952},
  2024.

\bibitem{ref62}
S.~Wu, J.~Luo, X.~Chen, L.~Li, X.~Zhao, T.~Yu, C.~Wang, Y.~Wang, F.~Wang,
  W.~Qiao \emph{et~al.}, ``Yuan 2.0-m32: Mixture of experts with attention
  router,'' \emph{arXiv preprint arXiv:2405.17976}, 2024.

\bibitem{ref59}
B.~Lenz, O.~Lieber, A.~Arazi, A.~Bergman, A.~Manevich, B.~Peleg, B.~Aviram,
  C.~Almagor, C.~Fridman, D.~Padnos \emph{et~al.}, ``Jamba: Hybrid
  transformer-mamba language models,'' in \emph{International Conference on
  Learning Representations}, vol. 2025, 2025, pp. 67\,959--67\,984.

\bibitem{ref60}
J.~Team, B.~Lenz, A.~Arazi, A.~Bergman, A.~Manevich, B.~Peleg, B.~Aviram,
  C.~Almagor, C.~Fridman, D.~Padnos \emph{et~al.}, ``Jamba-1.5: Hybrid
  transformer-mamba models at scale,'' \emph{arXiv preprint arXiv:2408.12570},
  2024.

\bibitem{ref54}
B.~Zoph, I.~Bello, S.~Kumar, N.~Du, Y.~Huang, J.~Dean, N.~Shazeer, and
  W.~Fedus, ``St-moe: Designing stable and transferable sparse expert models,''
  \emph{arXiv preprint arXiv:2202.08906}, 2022.

\bibitem{ref63}
D.~Dai, C.~Deng, C.~Zhao, R.~Xu, H.~Gao, D.~Chen, J.~Li, W.~Zeng, X.~Yu, Y.~Wu
  \emph{et~al.}, ``Deepseekmoe: Towards ultimate expert specialization in
  mixture-of-experts language models,'' in \emph{Proceedings of the 62nd annual
  meeting of the association for computational linguistics (volume 1: Long
  papers)}, 2024, pp. 1280--1297.

\bibitem{ref20}
A.~Liu, B.~Feng, B.~Xue, B.~Wang, B.~Wu, C.~Lu, C.~Zhao, C.~Deng, C.~Zhang,
  C.~Ruan \emph{et~al.}, ``Deepseek-v3 technical report,'' \emph{arXiv preprint
  arXiv:2412.19437}, 2024.

\bibitem{ref31}
K.~Samejima, K.~Doya, and M.~Kawato, ``Inter-module credit assignment in
  modular reinforcement learning,'' \emph{Neural Networks}, vol.~16, no.~7, pp.
  985--994, 2003.

\bibitem{ref32}
H.~Van~Seijen, B.~Bakker, L.~Kester \emph{et~al.}, ``Switching between
  different state representations in reinforcement learning,'' in
  \emph{Proceedings of the 26th IASTED International Conference on Artificial
  Intelligence and Applications}, 2008, pp. 226--231.

\bibitem{ref41}
Y.~Takahashi and M.~Asada, ``Modular learning systems for soccer robot,'' in
  \emph{Proceedings of the 4th International Symposium on Human and Artificial
  Intelligence Systems}, 2004, pp. 370--375.

\bibitem{ref42}
Y.~Takahashi, K.~Edazawa, and M.~Asada, ``Modular learning system and
  scheduling for behavior acquisition in multi-agent environment,'' in
  \emph{RoboCup 2004: Robot Soccer World Cup VIII}, 2005, pp. 548--555.

\bibitem{ref43}
Y.~Takahashi, K.~Edazawa, K.~Noma, and M.~Asada, ``Simultaneous learning to
  acquire competitive behaviors in multi-agent system based on a modular
  learning system,'' in \emph{2005 IEEE/RSJ International Conference on
  Intelligent Robots and Systems}.\hskip 1em plus 0.5em minus 0.4em\relax IEEE,
  2005, pp. 2016--2022.

\bibitem{ref33}
X.~B. Peng, G.~Berseth, and M.~Van~de Panne, ``Terrain-adaptive locomotion
  skills using deep reinforcement learning,'' \emph{ACM Transactions on
  Graphics (TOG)}, vol.~35, no.~4, pp. 1--12, 2016.

\bibitem{ref35}
X.~B. Peng, M.~Chang, G.~Zhang, P.~Abbeel, and S.~Levine, ``Mcp: Learning
  composable hierarchical control with multiplicative compositional policies,''
  \emph{Advances in neural information processing systems}, vol.~32, 2019.

\bibitem{ref34}
G.~E. Hinton, ``Training products of experts by minimizing contrastive
  divergence,'' \emph{Neural computation}, vol.~14, no.~8, pp. 1771--1800,
  2002.

\bibitem{ref75}
J.~Schulman, F.~Wolski, P.~Dhariwal, A.~Radford, and O.~Klimov, ``Proximal
  policy optimization algorithms,'' \emph{arXiv preprint arXiv:1707.06347},
  2017.

\bibitem{ref66}
T.~Haarnoja, A.~Zhou, P.~Abbeel, and S.~Levine, ``Soft actor-critic: Off-policy
  maximum entropy deep reinforcement learning with a stochastic actor,'' in
  \emph{International conference on machine learning}.\hskip 1em plus 0.5em
  minus 0.4em\relax Pmlr, 2018, pp. 1861--1870.

\bibitem{ref25}
J.~Ren, Y.~Li, Z.~Ding, W.~Pan, and H.~Dong, ``Probabilistic mixture-of-experts
  for efficient deep reinforcement learning,'' \emph{arXiv preprint
  arXiv:2104.09122}, 2021.

\bibitem{ref36}
R.~Akrour, D.~Tateo, and J.~Peters, ``Continuous action reinforcement learning
  from a mixture of interpretable experts,'' \emph{IEEE Transactions on Pattern
  Analysis and Machine Intelligence}, vol.~44, no.~10, pp. 6795--6806, 2021.

\bibitem{ref39}
M.~Vincze, L.~Ferrarotti, L.~L. Custode, B.~Lepri, and G.~Iacca, ``Smose:
  sparse mixture of shallow experts for interpretable reinforcement learning in
  continuous control tasks,'' in \emph{Proceedings of the AAAI Conference on
  Artificial Intelligence}, vol.~39, no.~20, 2025, pp. 20\,982--20\,990.

\bibitem{ref1}
S.~Mu and S.~Lin, ``A comprehensive survey of mixture-of-experts: Algorithms,
  theory, and applications,'' \emph{arXiv preprint arXiv:2503.07137}, 2025.

\bibitem{ref28}
S.~Huang, Z.~Zhang, T.~Liang, Y.~Xu, Z.~Kou, C.~Lu, G.~Xu, Z.~Xue, and H.~Xu,
  ``Mentor: mixture-of-experts network with task-oriented perturbation for
  visual reinforcement learning,'' in \emph{Proceedings of the 42nd
  International Conference on Machine Learning}, ser. ICML'25.\hskip 1em plus
  0.5em minus 0.4em\relax JMLR.org, 2025.

\bibitem{ref38}
W.~Song, H.~Zhao, P.~Ding, C.~Cui, S.~Lyu, Y.~Fan, and D.~Wang, ``Germ: A
  generalist robotic model with mixture-of-experts for quadruped robot,'' in
  \emph{2024 IEEE/RSJ International Conference on Intelligent Robots and
  Systems (IROS)}.\hskip 1em plus 0.5em minus 0.4em\relax IEEE, 2024, pp.
  11\,879--11\,886.

\bibitem{ref79}
T.~Kurutach, I.~Clavera, Y.~Duan, A.~Tamar, and P.~Abbeel, ``Model-ensemble
  trust-region policy optimization,'' \emph{arXiv preprint arXiv:1802.10592},
  2018.

\bibitem{ref80}
K.~Lee, M.~Laskin, A.~Srinivas, and P.~Abbeel, ``Sunrise: A simple unified
  framework for ensemble learning in deep reinforcement learning,'' in
  \emph{International conference on machine learning}.\hskip 1em plus 0.5em
  minus 0.4em\relax PMLR, 2021, pp. 6131--6141.

\bibitem{ref67}
N.~Vithayathil~Varghese and Q.~H. Mahmoud, ``A survey of multi-task deep
  reinforcement learning,'' \emph{Electronics}, vol.~9, no.~9, p. 1363, 2020.

\bibitem{ref68}
C.~D'Eramo, D.~Tateo, A.~Bonarini, M.~Restelli, and J.~Peters, ``Sharing
  knowledge in multi-task deep reinforcement learning,'' \emph{arXiv preprint
  arXiv:2401.09561}, 2024.

\bibitem{ref69}
L.~Sun, H.~Zhang, W.~Xu, and M.~Tomizuka, ``Paco: Parameter-compositional
  multi-task reinforcement learning,'' \emph{Advances in Neural Information
  Processing Systems}, vol.~35, pp. 21\,495--21\,507, 2022.

\bibitem{ref70}
C.~Devin, A.~Gupta, T.~Darrell, P.~Abbeel, and S.~Levine, ``Learning modular
  neural network policies for multi-task and multi-robot transfer,'' in
  \emph{2017 IEEE international conference on robotics and automation
  (ICRA)}.\hskip 1em plus 0.5em minus 0.4em\relax IEEE, 2017, pp. 2169--2176.

\bibitem{ref71}
R.~Yang, H.~Xu, Y.~Wu, and X.~Wang, ``Multi-task reinforcement learning with
  soft modularization,'' \emph{Advances in Neural Information Processing
  Systems}, vol.~33, pp. 4767--4777, 2020.

\bibitem{ref50}
P.~Tommasino, D.~Caligiore, M.~Mirolli, and G.~Baldassarre, ``A reinforcement
  learning architecture that transfers knowledge between skills when solving
  multiple tasks,'' \emph{IEEE Transactions on Cognitive and Developmental
  Systems}, vol.~11, no.~2, pp. 292--317, 2016.

\bibitem{ref26}
M.~Gimelfarb, S.~Sanner, and C.-G. Lee, ``Contextual policy transfer in
  reinforcement learning domains via deep mixtures-of-experts,'' in
  \emph{Uncertainty in Artificial Intelligence}.\hskip 1em plus 0.5em minus
  0.4em\relax PMLR, 2021, pp. 1787--1797.

\bibitem{ref22}
A.~Hendawy, J.~Peters, and C.~D'Eramo, ``Multi-task reinforcement learning with
  mixture of orthogonal experts,'' in \emph{International Conference on
  Learning Representations}, vol. 2024, 2024, pp. 6344--6365.

\bibitem{ref24}
S.~Sodhani, A.~Zhang, and J.~Pineau, ``Multi-task reinforcement learning with
  context-based representations,'' in \emph{International conference on machine
  learning}.\hskip 1em plus 0.5em minus 0.4em\relax PMLR, 2021, pp. 9767--9779.

\bibitem{ref23}
G.~Cheng, L.~Dong, W.~Cai, and C.~Sun, ``Multi-task reinforcement learning with
  attention-based mixture of experts,'' \emph{IEEE Robotics and Automation
  Letters}, vol.~8, no.~6, pp. 3812--3819, 2023.

\bibitem{ref78}
\BIBentryALTinterwordspacing
O.~Celik, A.~Taranovic, and G.~Neumann, ``Acquiring diverse skills using
  curriculum reinforcement learning with mixture of experts,'' in
  \emph{Proceedings of the 41st International Conference on Machine Learning},
  ser. Proceedings of Machine Learning Research, R.~Salakhutdinov, Z.~Kolter,
  K.~Heller, A.~Weller, N.~Oliver, J.~Scarlett, and F.~Berkenkamp, Eds., vol.
  235.\hskip 1em plus 0.5em minus 0.4em\relax PMLR, 21--27 Jul 2024, pp.
  5907--5933. [Online]. Available:
  \url{https://proceedings.mlr.press/v235/celik24a.html}
\BIBentrySTDinterwordspacing

\bibitem{ref44}
K.~M{\"u}lling, J.~Kober, O.~Kroemer, and J.~Peters, ``Learning to select and
  generalize striking movements in robot table tennis,'' \emph{The
  International Journal of Robotics Research}, vol.~32, no.~3, pp. 263--279,
  2013.

\bibitem{ref46}
Y.~Zhou, J.~Gao, and T.~Asfour, ``Movement primitive learning and
  generalization: Using mixture density networks,'' \emph{IEEE Robotics \&
  Automation Magazine}, vol.~27, no.~2, pp. 22--32, 2020.

\bibitem{ref47}
\BIBentryALTinterwordspacing
N.~Freymuth, N.~Schreiber, A.~Taranovic, P.~Becker, and G.~Neumann, ``Inferring
  versatile behavior from demonstrations by matching geometric descriptors,''
  in \emph{Proceedings of The 6th Conference on Robot Learning}, ser.
  Proceedings of Machine Learning Research, K.~Liu, D.~Kulic, and J.~Ichnowski,
  Eds., vol. 205.\hskip 1em plus 0.5em minus 0.4em\relax PMLR, 14--18 Dec 2023,
  pp. 1379--1389. [Online]. Available:
  \url{https://proceedings.mlr.press/v205/freymuth23a.html}
\BIBentrySTDinterwordspacing

\bibitem{ref48}
V.~Prasad, A.~Kshirsagar, D.~Koert, R.~Stock-Homburg, J.~Peters, and
  G.~Chalvatzaki, ``Moveint: Mixture of variational experts for learning
  human--robot interactions from demonstrations,'' \emph{IEEE Robotics and
  Automation Letters}, vol.~9, no.~7, pp. 6043--6050, 2024.

\bibitem{ref29}
G.~Qiao, G.~Liu, P.~Poupart, and Z.~Xu, ``Multi-modal inverse constrained
  reinforcement learning from a mixture of demonstrations,'' \emph{Advances in
  Neural Information Processing Systems}, vol.~36, pp. 60\,384--60\,396, 2023.

\bibitem{ref81}
S.~Huang, R.~F.~J. Dossa, C.~Ye, J.~Braga, D.~Chakraborty, K.~Mehta, and J.~G.
  Ara{\~A}{\v{s}}jo, ``Cleanrl: High-quality single-file implementations of
  deep reinforcement learning algorithms,'' \emph{Journal of Machine Learning
  Research}, vol.~23, no. 274, pp. 1--18, 2022.

\end{thebibliography}


\end{document}